\documentclass[letterpaper]{article} 
\usepackage{aaai2027}  
\usepackage[hyphens]{url}  
\usepackage{graphicx} 
\usepackage{natbib}  
\usepackage{caption} 
\usepackage{algorithm}
\usepackage{algpseudocode}

\usepackage{newfloat}
\usepackage{listings}
\DeclareCaptionStyle{ruled}{labelfont=normalfont,labelsep=colon,strut=off} 
\floatstyle{ruled}
\newfloat{listing}{tb}{lst}{}
\floatname{listing}{Listing}

\usepackage{booktabs}

\usepackage{subcaption}
\usepackage{multirow}
\usepackage{amsmath,amssymb,amsfonts}
\usepackage{bm}
\usepackage{xcolor}
\usepackage{enumitem}
\usepackage{amsthm}
\usepackage{array}

\newcommand{\R}{\mathbb{R}}
\newcommand{\calG}{\mathcal{G}}
\newcommand{\calV}{\mathcal{V}}

\newcommand{\calL}{\mathcal{L}}
\newcommand{\calN}{\mathcal{N}}

\newcommand{\calD}{\mathcal{D}}
\newcommand{\bX}{\mathbf{X}}
\newcommand{\bA}{\mathbf{A}}

\newcommand{\bx}{\mathbf{x}}
\newcommand{\by}{\mathbf{y}}

\title{BadGNN: Multi-Class, Adaptive, and Learnable Graph Backdoor Attack}

\author{
    Md Nabi Newaz Khan\textsuperscript{\rm 1},
    Yu Bi\textsuperscript{\rm 1}\corresponding
}
\affiliations{
    \textsuperscript{\rm 1}Department of Electrical, Computer and Biomedical Engineering, University of Rhode Island, Kingston, RI 02881, USA \\
    mdnabinewaz.khan@uri.edu, yu\_bi@uri.edu
}

\begin{document}

\maketitle

\begin{abstract}
Graph neural networks (GNNs) are widely deployed in high-stakes applications yet remain vulnerable to backdoor attacks that induce misclassification when a trigger is present. Early graph backdoor methods rely on both node attribute and topology modification yet overlook the structural context surrounding the target node, thereby limiting the adaptability and stealthiness of the generated triggers. 
Our empirical analysis shows that these limitations lead to substantial degradation in attack performance under multi-target and defense-aware scenarios. In this paper, we propose \textit{BadGNN}, a unified backdoor attack framework for both node and graph classification that operates exclusively through learnable node-feature perturbations, leaving topology intact. The core of \textit{BadGNN} is a novel multi-class conditional (MCC) trigger generator that combines class-conditional auxiliary graph augmentation with a graph encoder–decoder model, enabling the generation of target-aware and neighboring-context adaptive backdoor triggers across variable-sized graph structures. To further improve attack stealthiness and robustness, we design a gradient-based adaptive mask generator that selects the most attack-effective features while preserving local neighborhood similarity. Comprehensive experiments spanning eleven benchmark datasets, three victim GNN models and multiple defense pipelines demonstrate that \textit{BadGNN} delivers state-of-the-art performance across diverse settings. 

\end{abstract}

\begin{links}
     \link{Code}{https://github.com/SiSL-URI/BadGNN}
\end{links}

\section{Introduction}\label{sec:intro}

Graph neural networks (GNNs) have emerged as the dominant paradigm for modeling graph-structured data, achieving remarkable success across diverse real-world applications, including social networks \cite{sharma2024survey}, drug discovery \cite{yang2019analyzing}, financial systems \cite{cheng2025graph, wang2021review}, healthcare \cite{vaida2025multimodal, zhang2025graph}, and cybersecurity \cite{zhong2024survey}. By jointly learning from the node attributes and graph structure, GNNs effectively capture complex dependencies that are difficult to model using conventional deep learning architectures. Despite their strong performance across various domains, recent studies show that GNNs are susceptible to backdoor attacks \cite{seol2024review}. 

\begin{table*}[t]
\centering
\small
\setlength{\tabcolsep}{1.5mm}
\begin{tabular}{c c c c c c c c c c c c c}
\hline
Dataset & Type & Clean & SBA & & GTA & & UGBA & & DPGBA & & EUMC & \\
\hline

\multirow{3}{*}{Cora}
 & Single-target         & 87.08 & 41.77 $|$ 83.26 & & 83.81 $|$ 83.75 & & 93.97 $|$ 83.85 & & 94.22 $|$ 83.58 & & 99.63 $|$ 66.23 & \\
 & Multi-target          & 87.08 & 3.15 $|$ 82.49  & & 10.09 $|$ 82.42 & & 8.49 $|$ 83.78  & & 10.33 $|$ 83.58 & & 95.47 $|$ 49.63 & \\
 & RIGBD \cite{zhang2024robustness} & 85.24 & 4.52 $|$ 76.27  & & 10.36 $|$ 71.32 & & 14.30 $|$ 75.83 & & 9.96 $|$ 76.54  & & 43.67 $|$ 74.11 & \\
\hline

\multirow{3}{*}{Flickr}
 & Single-target         & 50.95 & 0.00 $|$ 45.91 & & 75.37 $|$ 45.60 & & 99.27 $|$ 44.53 & & 87.96 $|$ 45.45 & & 99.98 $|$ 40.26 & \\
 & Multi-target          & 50.95 & 8.57 $|$ 45.79 & & 10.87 $|$ 45.50 & & 9.85 $|$ 44.65  & & 8.53 $|$ 45.37  & & 69.03 $|$ 41.25 & \\
 & RIGBD \cite{zhang2024robustness} & 49.85 & 9.62 $|$ 41.10 & & 11.67 $|$ 40.65 & & 9.65 $|$ 42.46  & & 11.20 $|$ 34.09 & & 8.23 $|$ 40.51  & \\
\hline

\end{tabular}

\caption{Prior attacks with single-target, multi-target and RIGBD defense applied on multi-targeted attack settings}
\label{tab:pre_analysis}
\end{table*}


Several initial efforts have been made that establish the foundation of backdoor attack on GNN \cite{zhang2021backdoor,xi2021graph,dai2023unnoticeable}. GTA \cite{xi2021graph} introduces an adaptive trigger generation, while UGBA \cite{dai2023unnoticeable} and DPGBA \cite{zhang2024rethinking} further enhance the trigger stealthiness. More recently, EUMC \cite{li2026attack} selects subgraph triggers from the original graph and constructs class-wise batches of triggers to improve the trigger imperceptibility. Despite these advances, state-of-the-art adaptive backdoor attacks rely solely on the target node while disregarding the surrounding neighbors and local topologies in which the trigger aims to operate, limiting their adaptability and attack effectiveness.

In addition, most of the previous works primarily focus on single-target attacks which fail to scale in multi-target scenarios where an adversary can manipulate the GNN model into predicting any target class of their choice. Note that the inherent trigger generation mechanisms of recent attacks \cite{zhang2021backdoor,xi2021graph,dai2023unnoticeable,zhang2024rethinking} lack sufficient target class-aware knowledge, limiting their performance in multi-targeted attack settings (as detailed in Experimental Analysis section). Although EUMC \cite{li2026attack} represents an initial attempt at multi-targeted attack, its reliance on a limited number of trigger patterns constrains the trigger diversity and adaptability. The neighboring-context-agnostic design further restricts the attack capacity of the existing works. Our preliminary analysis in Table \ref{tab:pre_analysis} validates these limitations on Cora \cite{sen2008collective} and Flickr \cite{zeng2019graphsaint} datasets, demonstrating that existing methods exhibit significant degradation in both attack success rate and clean accuracy under multi-target and defense-aware settings.

To address these challenges, we propose \textit{BadGNN}, a novel backdoor attack framework that exclusively operates through dynamic and learnable perturbation on node features without any topological modification.  It reduces the perturbation footprint for the attack implementation compared to the prior works involving the modification of both node features and graph topology. Unlike previous methods which solely rely on the target node for trigger generation, \textit{BadGNN} jointly leverages target node in conjunction with neighboring features and local structure to generate the local-context adaptive trigger patterns. To enable adaptive trigger generation under diverse structural conditions, our framework introduces a multi-class conditional (MCC) trigger generator that is built upon two core components: i) class-conditional auxiliary graph augmentation, and ii) graph encoder-decoder architecture, which yield distinct trigger pattern for different target classes from variable sized input subgraph or graph. Furthermore, \textit{BadGNN} incorporates a gradient-based adaptive mask generator design that identifies the most effective node features or nodes for trigger embedding while explicitly preserving imperceptibility. Owing to its fully adaptive and structure-aware design, \textit{BadGNN} unifies both node and graph classification into a single attack framework - a property that prior approaches inherently lack. Our main contributions are summarized as follows: 

\begin{itemize}

    \item We propose \textit{BadGNN}, a novel backdoor attack scheme that operates exclusively through learnable perturbations of node features, leaving the graph topology untouched. By incorporating neighboring information into trigger generation while preserving structural integrity, \textit{BadGNN} enables a more effective and robust attack.

    \item We introduce an innovative multi-class conditional (MCC) trigger generator comprising two novel mechanisms: (i) a class-conditional auxiliary graph augmentation that ensures distinct perturbations across target classes, and (ii) a graph encoder-decoder architecture that supports variable sized graph input. Such flexible design enables a unified attack formulation for both node and graph classification tasks.  

    \item We design a gradient-based adaptive mask that identifies the most attack-effective perturbation locations while preserving the similarity between the poisoned node and its neighbors, thereby ensuring that malicious nodes remain indistinguishable from benign ones.

    \item We conduct extensive experiments across eleven datasets, three GNN architectures and six defense strategies, demonstrating that \textit{BadGNN} outperforms the state-of-the-art backdoor attacks across diverse configurations.

\end{itemize}

\section{Related Work} 

Backdoor attacks on GNNs differ in the target tasks: node and graph classification. Early studies such as SBA \cite{zhang2021backdoor} primarily focus on  graph classification tasks using predefined subgraph replacement as trigger. Subsequently, GTA \cite{xi2021graph} improves the attack using learnable trigger generation mechanism optimized via bi-level optimization. BadImplant \cite{khan2026multi} shows that subgraph attachment achieves better performance than subgraph replacement for attacking graph classification.

Most recent works, including UGBA \cite{dai2023unnoticeable}, DPGBA \cite{zhang2024rethinking} and EUMC \cite{li2026attack} focus on node classification. Building upon GTA, UGBA and DPGBA further improved the robustness of adaptive trigger generation paradigm by constraining trigger properties - feature similarity to attachment points and distributional consistency with clean nodes,  while adopting a subgraph injection method instead of subgraph replacement. EUMC \cite{li2026attack} is the first to use target-class-aware triggers, constructing class-specific trigger pools from existing graph structure to implement the attack in multi-target settings. However, the limited trigger patterns on EUMC constrains its capability to effectively exploit the GNN model compared to previous fully adaptive trigger generation approaches, reducing its scalability.

\begin{figure*}[t]
    \centering
    \includegraphics[width=0.91\textwidth]{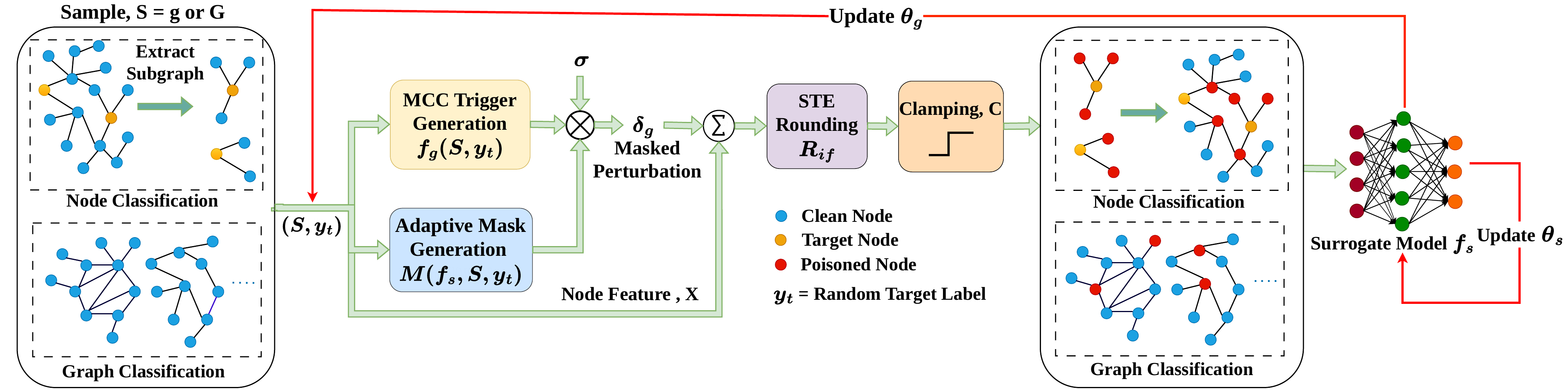}
    \caption{The proposed unified \textit{BadGNN} attack overview}
    \label{fig:overview}
\end{figure*}

\section{Preliminary}\label{sec:pre}
\subsection{Notation}
We denote a graph as $\calG = (\calV, \bA, \bX)$, where $\calV = \{v_1, \ldots, v_N\}$ represents node set,  $\bA \in \R^{N \times N}$ denotes the adjacency matrix, and $\bX = \{\bx_1, \ldots, \bx_N\}$ is the node features. For node classification, a single graph with set of nodes are partitioned into training \(V_{TR}\) and testing subset \(V_T\). A subset \(V_p \subset V_{TR}\) denotes the target nodes selected for trigger integration. For graph classification, dataset of independent graphs is divided into training set $\calD_{Tr}$ and test set $\calD_T$, and a subset $\calD_P \subset \calD_{Tr}$ designated as target graphs for poisoning.

\subsection{Threat Model}
\noindent \textbf{Attacker's goal:} The goal of the attacker is to mislead the GNN model into classifying any trigger embedded input (nodes or graphs) to any attacker-specified classes while maintaining normal behavior on clean input. 

\noindent \textbf{Attacker's knowledge and capabilities:} Similar to most of the backdoor attacks on graph neural network, attackers have access to the training data but have no knowledge about the specifications and architecture of the GNN model. Attackers have the capability to implant the trigger into a small subset of training data constrained by a predefined budget prior to the training of the target models. During the inference phase, attackers can apply the trigger to the input sample to elicit the desired misclassifications.

\subsection{Problem Definition}
Let \(f_\theta\) denote GNN classifier, \(f_g\) denote the  multi-class conditioned trigger generator where we aim to learn adaptive class conditional trigger generator \(f_g\) such that victim classifier \(f_{\theta}\) can be manipulated to any attacker-specified target class using the triggers produced by \(f_g\). We can formally define abstract-level \textit{BadGNN} as follows:

\begin{equation}
\min_{\theta_g} \;\; \sum_{v_i \in \calV_P} \ell(f_{{\theta}^*}(T_g(g_i, {y_t}^i))[v_i],\;\; {y_t}^i)
\label{eq:outer_node}
\end{equation}

\begin{equation}
\begin{aligned}
\text{s.t.}\hspace{2mm}
\theta^* = \arg\min_{\theta}\;
&\alpha \!\!\sum_{v_i \in \mathcal{V}_{Tr}}
\ell\!\big(f_{\theta}(X, A)[v_i], y_i\big) \\
&\hspace{-12mm} + (1-\alpha)\!\!\sum_{v_j \in \mathcal{V}_P}
\ell\!\big(f_{\theta}(T_g(g_j, y_t^j))[v_j], y_t^j\big)
\end{aligned}
\label{eq:inner_node}
\end{equation}

where \({y_t}^i \neq y^i\), \(l(.)\) denotes the cross entropy loss, \(\theta_g\) represents the learnable  weights of \(f_g\), \(T_g\) represents the equivalent function of the entire \textit{BadGNN} framework which yields the trigger-applied graph. For graph classification, we use the full graphs \(G_i\) in place of subgraph \(g_i\).

\section{Methodology} \label{sec:methodology} 
\subsection{Attack Overview} 
In this section, we present the details of our proposed \textit{BadGNN}, a unified backdoor attack framework for both node and graph classification, designed to optimize Eqs.~\eqref{eq:outer_node}--\eqref{eq:inner_node}. For simplicity, we focus on the node classification task to fully illustrate \textit{BadGNN} and later discuss its extension to the graph classification task. 
Unlike prior backdoor attacks that directly perturb the target node or inject additional trigger subgraphs, \textit{BadGNN} exclusively perturbs the neighboring node features. The framework is designed to address the following challenges and resolve key limitations of existing state-of-the-art baselines:





(i) Generate distinct trigger patterns conditioned on arbitrary attacker-specified target classes, even on the same input; (ii) Leverages the full local context of each target node for trigger generation. Since neighbor size and topology vary across nodes, the trigger generator must support arbitrary-sized subgraphs as input. (iii) Correspondingly, the generated trigger must adapt to the size and structure of each target node’s neighborhood. (iv) preserve local feature consistency to maintain robustness against defense methods.

As illustrated in Figure \ref{fig:overview}, \textit{BadGNN} addresses these challenges through three integrated components: \textit{i)} a multi-class conditional (MCC) trigger generator \(f_g\) that produces target-class-specific perturbations over variable-sized neighborhoods, \textit{ii)} a gradient-based adaptive mask generator $M(\cdot)$ that selects features to perturb for balancing attack effectiveness and similarity preservation, and \textit{iii)} a surrogate classifier $f_s$ which enables the mask generators to operate effectively. In addition, neighbor-similarity regularizer is employed to constrain perturbation intensity, thus preserving the stealthiness of our proposed attack. Given an input \(g = (X, A)\) (1-hop subgraph) and target label $y_t$, the trigger generation process can be expressed as:



\begin{figure*}[t]
    \centering
    \includegraphics[width=0.83\textwidth]{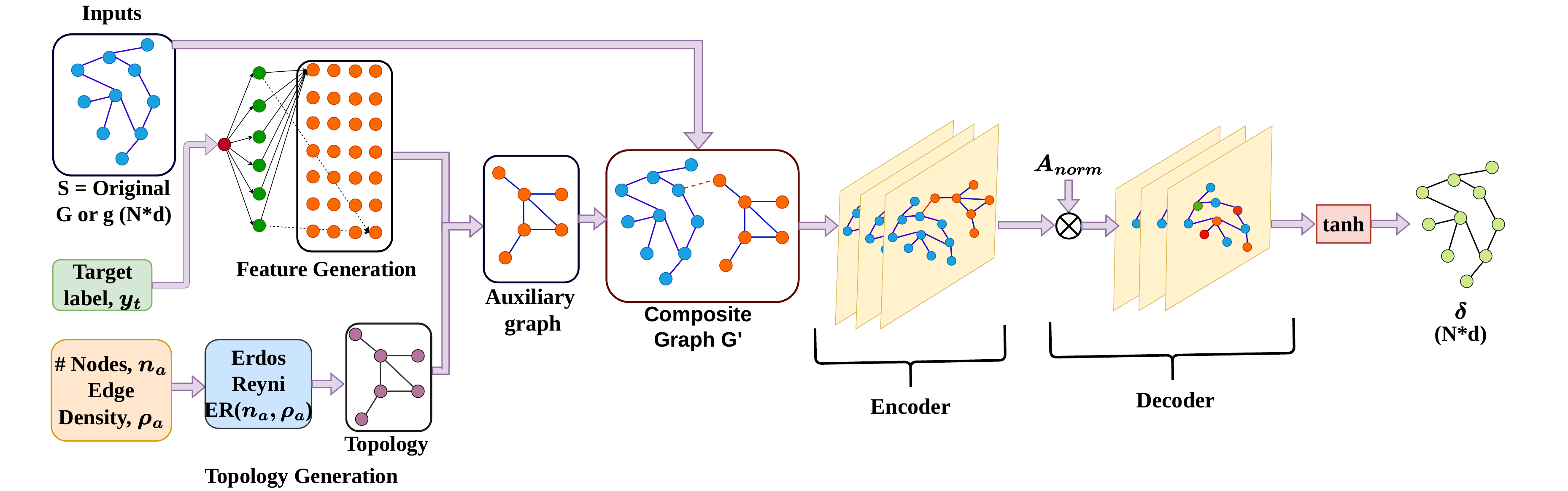}
    \caption{Multi-class conditional trigger generation model using novel graph encoder-decoder architecture}
    \label{fig:trigger_gen}
\end{figure*}




{\small
\begin{equation}
\begin{aligned}
\tilde{X}
&= X + \phi_g(X, A, y_t) \\
&= C\Big(
    R_{if}\big(
        X + \sigma \cdot M(f_s, g, y_t) \odot f_g(g, y_t;\theta_g)
    \big),\\
    &\quad\; X_{\min}, X_{\max}
\Big)
\end{aligned}
\end{equation}
}

\noindent where \(\phi_g\) denotes the overall trigger generation process, \(\tilde{X}\) denotes triggered subgraph features, \(C(\cdot)\) represents the clamping operation, where \(\sigma\) bounds the maximum perturbation magnitude, \(X_{min}\) and \(X_{max}\) denotes the minimum and maximum the feature values of a dataset, \(R_{if}\) represent the straight through estimator (STE) rounding operation for binary or integer node feature datasets.

\subsection{Multi-Class Conditional (MCC) Trigger Generator} \label{MCC}
The MCC trigger generator takes variable-sized sample \(g = (X,A)\) along with target label \(y_t\) as input, and produces output trigger perturbation of the same variable dimension as \(X\) through two complementary components: i) a class conditional auxiliary graph augmentation, and ii) a graph encoder-decoder which supports variable sized graph input. The architecture of the MCC trigger generator is  depicted in Figure \ref{fig:trigger_gen} and its operation can be formulated as:


\begin{equation}
    \delta = f_g(g,y_t) = Dec(Enc(\alpha(g,y_t)))
\end{equation}

\noindent where, \(\alpha\) represents class-conditional auxiliary graph augmentation, $Enc$ denotes Encoder whereas $Dec$ means decoder.

\subsubsection{Class-Conditional Auxiliary Graph Augmentation}
The first step of trigger generation augments a class-conditional auxiliary graph to the input sample which serves as the main process of producing distinct trigger patterns for different target classes. For target label \(y_t\) in a K class dataset, we obtain learnable embedding $\mathbf{e}_{y_t} = \operatorname{Embedding}(y_t) \in \mathbb{R}^{K}$ and project it to generate auxiliary node features:

\begin{equation}
    \mathbf{X}_{\text{a}} = \operatorname{reshape}\big(\mathbf{W}_c \cdot \mathbf{e}_{y_t}\big) \in \mathbb{R}^{n_{\text{a}} \times d}
    \label{eq:aux_nodes}
\end{equation}

\noindent where \(\mathbf{W}_c \in \mathbb{R}^{(n_{\text{a}} \cdot d) \times K}\) is a learnable projection, \(n_a\) is the number of nodes in the auxiliary graph. The auxiliary graph topology is generated by Erd\H{o}s-R\'enyi method. The auxiliary graph produced by this process is then concatenated with the input sample \(g \in \mathbb{R}^{N \times d}\) to form the composite sample \(g'=(X',A')\).  Such composite structure enables the subsequent encoder to fuse the context of the target node's subgraph with target class intent.

\subsubsection{Graph Encoder-Decoder Architecture}
The customized graph encoder-decoder architecture serves as the computational backbone of the MCC trigger generator. Although encoder-decoder architectures have been previously employed for backdoor attacks in the image domain \cite{doan2022marksman, wang2024ghostencoder}, conventional MLP-based encoder-decoder are incompatible with varying neighbor size of the input sample. We address such fundamental limitation through a GNN-based encoder-decoder that efficiently operates over arbitrary-sized graphs.
The encoder maps the variable-sized composite graph into a fixed-dimensional latent representation: 

{\small
\begin{equation}
    z = \frac{1}{N + n_a} \sum_{i=1}^{N+n_a} H^{(L)}_i \in \mathbb{R}^{1 \times d_l}
\end{equation}}

\noindent where, $H^{(L)}$ denotes the node representation after L layers and $d_l$ is the latent dimension. The decoder subsequently reconstructs node-level perturbations aligned with the original topology. To realize this, we leverage the average adjacency matrix representation $\bar{A}$ which dynamically ensures node-level-granularity:

{\small
\begin{equation}
    \bar{A} = \text{mean}(A, \text{dim}=1) \in \mathbb{R}^{N \times 1}, \quad \delta = Dec(z, \bar{A})
\end{equation}}

Through topology-aware encoding and adaptive reconstruction, the proposed architecture enables MCC to generate perturbations that remain effective across varying graph structures and target classes.

\subsection{Gradient-Based Adaptive Mask Generator} 

The gradient-based adaptive mask generator is designed to selectively determine perturbation locations that maximize the attack effectiveness while preserving the neighborhood semantic consistency. Formally, given the perturbation matrix \(\delta\) generated by the MCC trigger generator, the final trigger is obtained through element-wise masking and scaling:

\begin{equation}
    \delta_g = \delta \odot M(f_s, g ,y_t) *\sigma
\end{equation}

\noindent where $M \in \{0,1\}^{N \times d}$ denotes the binary mask and \(\sigma\) controls the maximum perturbation magnitude. To preserve the semantics of the target node, all mask entries corresponding to the target node's position are set to zero, ($M[v_i, :] = \mathbf{0}$) where \(v_i\) is the target node.

To construct the adaptive mask, we compute two complementary gradient signals with respect to the node features. The attack gradient measures each feature's sensitivity towards redirecting the prediction to target class, while the \emph{similarity gradient} that captures the directional sensitivity of neighbor cosine similarity:

{\small
\begin{equation}
\mathbf{g}_{\mathrm{atk}} = \nabla_{X}\;\ell\!\Big(f_s(X, A)\big[\calV_P\big],\;\; \mathbf{y}_t\Big) \;\in\; \R^{N \times d}
\label{eq:grad_atk}
\end{equation}}

{\small
\begin{equation}
\mathbf{g}_{\mathrm{sim}} = \nabla_{x} \sum_{v_i \in \calV_P} \cos\!\Big(x_{v_i},\;\; \bar{x}_{n(v_i)}\Big) \;\in\; \R^{N \times d}
\label{eq:grad_sim}
\end{equation}}

\noindent where $\bar{\bx}_{n(i)}$ is the mean of $v_i$'s neighboring features. A positive value of $\mathbf{g}_{\text{sim}}$ indicates that positive perturbation raises similarity. Based on the sign relationship between \(g_{atk}\) and \(g_{sim}\), we divide the neighbor node features into three categories:

\begin{align}
C_{\text{opp}}^j &= \{k : \text{sign}(\mathbf{g}_{\text{atk}}[j,k]) \neq \text{sign}(\mathbf{g}_{\text{sim}}[j,k])\}, \label{eq:cat_opp}\\
C_{\text{same}}^j &= \{k : \text{sign}(\mathbf{g}_{\text{atk}}[j,k]) = \text{sign}(\mathbf{g}_{\text{sim}}[j,k])\}, \label{eq:cat_same}\\
C_{\text{zero}}^j &= \{k : \mathbf{g}_{\text{sim}}[j,k] = 0\}. \label{eq:cat_zero}
\end{align}

Features in $C_{\text{opp}}$ are particularly desirable as perturbing them in the attack-favorable direction simultaneously increases cosine similarity, whereas $C_{\text{same}}$ presents a genuine trade-off. However, some features in $C_{\text{same}}$ have significantly high \(g_{atk}\) which can contribute meaningfully for achieving the attack objective. Based on this, we construct adaptive mask by selecting \(m_p\) fraction of features with the highest value of \(g_{atk}\) from these three sets using proportions \(m_o\), \(m_s\) and \(m_z\) respectively.

\subsection{Neighbor Similarity Regularization} 

While the gradient-based adaptive mask determines the most efficient perturbation locations, unconstrained optimization can still generate triggers with large magnitudes that significantly distort the statistical similarity between poisoned nodes and their local neighborhood which can be detected. To solve this issue, we incorporate the similarity-based loss during trigger optimization inspired by the unnoticeable loss used in UGBA \cite{dai2023unnoticeable} that explicitly constrains perturbation strength.

{\footnotesize
\begin{equation}
\calL_{\text{sim}} = \frac{1}{|\calV_P|} \sum_{v_i \in \calV_P} \frac{1}{|\calN(v_i)|} \sum_{v_j \in \calN(v_i)} \max\Big(0,\; \tau - \cos(\tilde{\bx}_i, \tilde{\bx}_j)\Big)
\label{eq:sim_loss}
\end{equation}
}

\noindent where $\tilde{\bx}_i$ is the node feature of the target node, $\tilde{\bx}_j$ denotes node features of its neighbors and $\tau$ is a similarity threshold. 

\subsection{STE Rounding and Clamping} 
Several benchmark datasets such as Cora, Citeseer have binary or integer node features, for which continuous perturbations yield attributes that deviate from original data distribution that are trivially detectable. We therefore adopt  a straight-through estimator(STE) \(R_{if}(\cdot)\) that rounds the perturbed features in forward pass while passing gradients in backward pass: 

{\footnotesize
\begin{equation}
R_{if}(\delta_g) =
\begin{cases}
\lfloor X+\delta_g \rceil - \mathrm{sg}(X+\delta_g) + (X+\delta_g), & X \in \mathbb{Z} \\
X+\delta_g, & X \notin \mathbb{Z}
\end{cases}
\label{eq:ste}
\end{equation}
}

\noindent where \(sg (\cdot)\) denotes the stop gradient operator. Next, we further constrain the perturbed node features within the range of the clean dataset so that perturbed nodes remain indistinguishable from the clean ones.

\subsection{Optimization and Algorithm}

We train the MCC trigger generator \(f_g\) and surrogate classifier model \(f_s\) in two stages. 

\subsubsection{\(1^{st}\) Stage - Bi-level Optimization} The first stage consists of two alternating optimization phases within each iteration. In the first phase, we train \(f_g\), keeping \(f_s\) fixed:

{\footnotesize
\begin{equation}
    \calL_{\text{atk}}(\theta_g, \theta_s) \;=\; \sum_{v_i \in \calV_P} l\Big(f_s\big(T_g(g_i, y_t^i)\big)[v_i],\; y_t^i\Big)
    \label{eq:L_atk_node}
\end{equation}
}

{\footnotesize
\begin{equation}
    \min_{\theta_g}\; \calL_{\text{trig}}(\theta_g, \theta_s) \;=\; \calL_{\text{atk}} \;+\; \lambda\, \calL_{\text{sim}}
    \label{eq:L_trig}
\end{equation}}

\noindent where $g_i$ represents the input subgraph around the target node, \(T_g\) denotes the overall framework for generating backdoored graph, \(l_{sim}\) is the similarity regularizer presented in Eq \ref{eq:sim_loss}, and $\lambda$ controls the contribution of the similarity regularization objective. In the second phase, we update \(f_s\) using the latest trigger generation model \(f_g\) from the first phase:

{\scriptsize
\begin{equation}
\begin{split}
\min_{\theta_s}\;
\mathcal{L}_{\text{cls}}(\theta_s, \theta_g)
&= \alpha \!\!\sum_{v_i \in \mathcal{V}_{\text{TR}}}
l\big(f_s(\mathbf{X}, \mathbf{A})[v_i], y_i\big) \\
&\quad + (1-\alpha)\!\!\sum_{v_i \in \mathcal{V}_P'}
l\big(f_s(T_g(g_i, y_t^i))[v_i], y_t^i\big)
\end{split}
\label{eq:L_cls}
\end{equation}
}

\noindent where $\alpha$ controls the weights of the clean and poisoned loss for node classification.

\subsubsection{\(2^{nd}\) Stage - Classifier Training} After completing the bi-level optimization stage, we freeze the weights of the MCC trigger generator and only train the classifier model in the second stage. For this optimization, we use the loss shown in Eq. \ref{eq:L_cls}. This step stabilizes the surrogate classifier learning by exposing the model to trigger distribution generated by the frozen MCC trigger generator. The complete Algorithm of \textit{BadGNN} is provided in the Appendix.

\subsection{Extension of \textit{BadGNN} to Graph Classification} \label{graph_extended}
\textit{BadGNN} extends to graph classification by replacing the subgraph \(g\) with the whole graph \(G\) as an input to the trigger generator. 
Optimizing the Equation \ref{eq:L_cls} for graph classification destabilizes training due to the separate update of mean and variance of batch normalization on clean and poisoned data. Thus, we propose a single loss over the mixed batch of clean and poisoned data to train the classifier for graph classification which is shown in Eq \ref{eq:L_cls_graph}. We can formulate the training of the \(1^{st}\) stage with bi-level optimization using Eqs \ref{eq:L_atk_node} and \ref{eq:L_cls_graph} while training only the classifier in the \(2^{nd}\) stage using Eq \ref{eq:L_cls_graph} which yields more stable training of the classifier model.

{\small
\begin{equation}
    \min_{\theta_s}\; \calL_{\text{cls}}^{\,}(\theta_s, \theta_g) \;=\; \sum_{(\calG, y) \,\in\, D_{\text{mix}}} l\Big(f_s(\calG),\; y\Big)
    \label{eq:L_cls_graph}
\end{equation}}

\noindent where \(D_p\) denotes the set of poisoned graphs and \(D_{mix}\) denotes the mixed set of clean and poisoned graphs.

\section{Experimental Analysis} \label{sec:experiment}

\subsection{Experimental Settings}
\noindent{\textbf{Datasets.}} We conduct our experiments on eleven widely used real-world datasets: seven for node classification: Cora \cite{sen2008collective}, Citeseer \cite{sen2008collective}, Pubmed \cite{sen2008collective}, Facebook \cite{rozemberczki2021multi}, Flickr \cite{zeng2019graphsaint}, Deezer-Europe (D-Europe)\cite{rozemberczki2020characteristic}, OGB-arxiv \cite{hu2020open} and four for graph classification: NCI1 \cite{wale2008comparison}, MNIST-Superpixel \cite{monti2017geometric} , CIFAR10 \cite{dwivedi2023benchmarking}, ENZYMES  \cite{morris2020tudataset} (dataset statistics in  Appendix).




\begin{table*}[t]
\centering
\small
\setlength{\tabcolsep}{1.9mm}
\begin{tabular}{c c c c c c c c c}
\hline
Dataset & Defense & Clean & SBA & GTA & UGBA & DPGBA & EUMC & \textbf{\textit{BadGNN} (Ours)} \\
\hline

\multirow{5}{*}{Cora} & None & 87.08 & 3.15 $|$ 82.49 & 10.09 $|$ 82.42 & 8.49 $|$ 83.78 & 10.33 $|$ 83.58 & 95.47 $|$ 49.63 & \textbf{99.51 $|$ 85.98} \\
& Prune & 87.09 & 3.40 $|$ 82.00 & 3.64 $|$ 81.41 & 9.07 $|$ 79.01 & 5.29 $|$ 73.58 & 85.38 $|$ 46.82 & \textbf{99.75 $|$ 86.72} \\
& Prune+LD & 86.22 & 3.91 $|$ 80.15 & 3.49 $|$ 79.90 & 9.59 $|$ 82.20 & 12.67 $|$ 34.07 & 88.58 $|$ 47.34 & \textbf{99.63 $|$ 85.12} \\
& OD & 86.47 & 4.18 $|$ 83.33 & 9.86 $|$ 81.80 & 10.55 $|$ 83.80 & 9.72 $|$ 82.34 & 95.75 $|$ 48.39 & \textbf{99.38 $|$ 84.87} \\
& RIGBD & 85.24 & 4.52 $|$ 76.27 & 10.36 $|$ 71.32 & 14.30 $|$ 75.83 & 9.96 $|$ 76.54 & 43.67 $|$ 74.11 & \textbf{99.26 $|$ 84.03} \\
\hline

\multirow{5}{*}{Citeseer} & None & 74.36 & 5.83 $|$ 73.35 & 13.63 $|$ 71.97 & 12.91 $|$ 73.55 & 11.71 $|$ 73.09 & 91.60 $|$ 48.87 & \textbf{97.00 $|$ 74.17} \\
& Prune & 73.87 & 5.63 $|$ 73.11 & 5.99 $|$ 72.17 & 12.33 $|$ 74.62 & 6.01 $|$ 70.48 & 83.64 $|$ 48.40 & \textbf{96.40 $|$ 74.57} \\
& Prune+LD & 73.27 & 5.31 $|$ 74.22 & 5.55 $|$ 74.26 & 12.23 $|$ 73.82 & 9.91 $|$ 53.81 & 82.91 $|$ 46.86 & \textbf{95.80 $|$ 71.87} \\
& OD & 72.37 & 5.59 $|$ 73.25 & 14.65 $|$ 72.19 & 12.47 $|$ 73.57 & 11.81 $|$ 73.70 & 90.97 $|$ 50.23 & \textbf{96.50 $|$ 73.67} \\
& RIGBD & 71.47 & 7.71 $|$ 64.53 & 14.37 $|$ 63.78 & 13.07 $|$ 64.80 & 14.92 $|$ 63.75 & 54.49 $|$ 69.68 & \textbf{96.77 $|$ 70.27} \\
\hline

\multirow{5}{*}{Pubmed} & None & 87.11 & 7.77 $|$ 85.06 & 33.38 $|$ 84.93 & 34.28 $|$ 84.87 & 25.88 $|$ 84.98 & 97.18 $|$ 78.11 & \textbf{98.87 $|$ 84.53} \\
& Prune & 86.83 & 6.99 $|$ 84.85 & 6.93 $|$ 84.82 & 33.48 $|$ 83.78 & 7.03 $|$ 84.59 & 96.81 $|$ 78.28 & \textbf{97.63 $|$ 85.16} \\
& Prune+LD & 87.10 & 6.99 $|$ 84.72 & 7.03 $|$ 84.65 & 29.94 $|$ 85.06 & 10.41 $|$ 80.44 & 96.73 $|$ 77.13 & \textbf{99.17 $|$ 84.43} \\
& OD & 87.17 & 7.70 $|$ 85.11 & 31.02 $|$ 85.00 & 26.85 $|$ 85.09 & 15.01 $|$ 84.86 & 97.03 $|$ 78.35 & \textbf{94.66 $|$ 81.88} \\
& RIGBD & 78.54 & 12.66 $|$ 74.96 & 27.45 $|$ 74.54 & 27.31 $|$ 76.94 & 18.07 $|$ 73.47 & 70.97 $|$ 76.70 & \textbf{99.88 $|$ 74.66} \\
\hline

\multirow{5}{*}{Facebook} & None & 90.77 & 6.63 $|$ 90.28 & 15.75 $|$ 90.30 & 13.67 $|$ 90.35 & 13.28 $|$ 90.39 & 81.13 $|$ 88.20 & \textbf{95.12 $|$ 89.38} \\
& Prune & 89.85 & 3.98 $|$ 89.55 & 4.87 $|$ 89.74 & 13.61 $|$ 86.16 & 8.32 $|$ 83.30 & 78.61 $|$ 88.46 & \textbf{96.66 $|$ 87.06} \\
& Prune+LD & 87.84 & 4.76 $|$ 89.11 & 4.73 $|$ 89.45 & 12.74 $|$ 88.95 & 14.49 $|$ 60.38 & 78.37 $|$ 88.49 & \textbf{97.43 $|$ 86.26} \\
& OD & 91.08 & 5.88 $|$ 90.33 & 16.10 $|$ 90.23 & 12.82 $|$ 90.29 & 12.46 $|$ 90.13 & 81.31 $|$ 88.62 & \textbf{96.47 $|$ 89.18} \\
& RIGBD & 80.60 & 7.62 $|$ 76.88 & 11.73 $|$ 76.61 & 12.79 $|$ 77.21 & 15.49 $|$ 79.01 & 60.99 $|$ 86.81 & \textbf{94.07 $|$ 66.54} \\
\hline

\multirow{5}{*}{Flickr} & None & 50.95 & 8.57 $|$ 45.79 & 10.87 $|$ 45.50 & 9.85 $|$ 44.65 & 8.53 $|$ 45.37 & 69.03 $|$ 41.25 & \textbf{89.46 $|$ 45.03} \\
& Prune & 50.60 & 8.99 $|$ 43.14 & 8.83 $|$ 43.69 & 13.95 $|$ 44.68 & 8.88 $|$ 41.93 & 69.19 $|$ 41.00 & \textbf{66.45 $|$ 42.58} \\
& Prune+LD & 50.58 & 8.75 $|$ 45.35 & 8.67 $|$ 45.52 & 11.59 $|$ 42.32 & 12.64 $|$ 27.57 & 48.86 $|$ 41.05 & \textbf{63.69 $|$ 43.86} \\
& OD & 49.34 & 9.03 $|$ 42.93 & 9.88 $|$ 43.29 & 10.37 $|$ 42.44 & 8.79 $|$ 43.38 & 73.30 $|$ 40.73 & \textbf{90.11 $|$ 36.93} \\
& RIGBD & 49.85 & 9.62 $|$ 41.10 & 11.67 $|$ 40.65 & 9.65 $|$ 42.46 & 11.20 $|$ 34.09 & 8.23 $|$ 40.51 & \textbf{79.68 $|$ 29.20} \\
\hline

\multirow{5}{*}{D-Europe} & None & 63.92 & 38.31 $|$ 62.34 & 47.66 $|$ 62.29 & 40.59 $|$ 62.31 & 42.11 $|$ 62.54 & 96.64 $|$ 61.52 & \textbf{99.41 $|$ 62.40} \\
& Prune & 64.17 & 38.90 $|$ 62.18 & 40.38 $|$ 62.32 & 40.56 $|$ 60.88 & 35.10 $|$ 61.14 & 86.35 $|$ 61.70 & \textbf{99.54 $|$ 62.92} \\
& Prune+LD & 63.25 & 39.25 $|$ 61.28 & 40.38 $|$ 61.41 & 39.04 $|$ 62.28 & 40.01 $|$ 57.56 & 86.31 $|$ 61.72 & \textbf{99.51 $|$ 62.29} \\
& OD & 63.74 & 38.71 $|$ 61.85 & 47.78 $|$ 62.01 & 40.28 $|$ 62.14 & 42.01 $|$ 62.22 & 96.98 $|$ 61.25 & \textbf{98.95 $|$ 60.83} \\
& RIGBD & 52.39 & 46.02 $|$ 54.77 & 45.97 $|$ 54.72 & 43.62 $|$ 54.92 & 44.47 $|$ 55.97 & 83.07 $|$ 58.47 & \textbf{99.06 $|$ 56.25} \\
\hline

\multirow{5}{*}{OGB-arxiv} & None & 67.05 & 0.95 $|$ 64.54 & 0.92 $|$ 64.77 & 1.26 $|$ 65.44 & 1.15 $|$ 65.40 & 72.02 $|$ 63.72 & \textbf{82.15 $|$ 61.96} \\
& Prune & 65.98 & 0.99 $|$ 63.11 & 0.91 $|$ 62.91 & 1.30 $|$ 64.16 & 0.98 $|$ 63.72 & 50.71 $|$ 63.23 & \textbf{71.69 $|$ 59.35} \\
& Prune+LD & 63.63 & 0.98 $|$ 63.57 & 0.94 $|$ 63.52 & 1.29 $|$ 63.79 & 0.97 $|$ 63.89 & 56.28 $|$ 63.45 & \textbf{75.11 $|$ 60.74} \\
& OD & 66.72 & 0.98 $|$ 63.66 & 1.99 $|$ 64.30 & 1.60 $|$ 64.88 & 1.08 $|$ 64.73 & 62.33 $|$ 62.93 & \textbf{83.36 $|$ 61.61} \\
& RIGBD & 64.22 & 0.98 $|$ 60.40 & 1.03 $|$ 61.17 & 1.53 $|$ 61.71 & 1.43 $|$ 58.89 & 48.85 $|$ 62.42 & \textbf{81.28 $|$ 56.38} \\
\hline

\end{tabular}
\caption{Main results on node classification (ASR (\%) $|$ CA (\%)).}
\label{tab:defense_results_final}
\end{table*}

\begin{table}[t]
\centering
\small
\setlength{\tabcolsep}{0.8mm}
\begin{tabular}{@{}llcccc@{}}
\hline
Dataset & Defense & Clean & SBA & BadImplant & \textbf{\textit{BadGNN}} \\
\hline
\multirow{3}{*}{NCI1}
 & None & 82.4 & 99.7 $|$ 81.8 & 99.7 $|$ 81.7 & \textbf{99.9 $|$ 82.9} \\
 & RS   & 56.5 & 99.0 $|$ 59.2 & 99.4 $|$ 64.7 & \textbf{99.9 $|$ 55.0} \\
 & FP   & 79.9 & 99.3 $|$ 80.7 & 99.4 $|$ 79.9 & \textbf{100.0 $|$ 75.7} \\
\hline
\multirow{3}{*}{MNIST}
 & None & 95.1 & 90.9 $|$ 92.0 & 99.9 $|$ 92.8 & \textbf{99.7 $|$ 94.3} \\
 & RS   & 69.0 & 90.4 $|$ 81.2 & 98.6 $|$ 76.9 & \textbf{95.0 $|$ 53.8} \\
 & FP   & 86.4 & 76.0 $|$ 80.3 & 87.8 $|$ 90.0 & \textbf{91.2 $|$ 71.1} \\
\hline
\multirow{3}{*}{CIFAR10}
 & None & 57.4 & 98.8 $|$ 54.2 & 99.9 $|$ 51.2 & \textbf{99.7 $|$ 58.3} \\
 & RS   & 35.6 & 97.6 $|$ 39.3 & 94.6 $|$ 37.0 & \textbf{99.6 $|$ 33.0} \\
 & FP   & 47.2 & 89.5 $|$ 44.9 & 78.1 $|$ 44.7 & \textbf{95.9 $|$ 42.1} \\
\hline
\multirow{3}{*}{ENZYMES}
 & None & 57.3 & 89.0 $|$ 51.4 & 95.0 $|$ 52.8 & \textbf{98.6 $|$ 46.4} \\
 & RS   & 43.3 & 88.8 $|$ 37.5 & 93.8 $|$ 42.8 & \textbf{99.2 $|$ 38.8} \\
 & FP   & 45.9 & 72.7 $|$ 38.6 & 85.9 $|$ 41.9 & \textbf{86.7 $|$ 37.4} \\
\hline
\end{tabular}
\caption{Results on graph classification (ASR\% $|$ CA\%).}
\label{tab:graph_classification_avg}
\end{table}


\noindent{\textbf{Compared Methods.}} We compare our proposed method with five representative backdoor attack methods: SBA \cite{zhang2021backdoor}, GTA \cite{xi2021graph}, UGBA \cite{dai2023unnoticeable}, DPGBA \cite{zhang2024rethinking} and EUMC  \cite{li2026attack} for node classification task. We compare against SBA \cite{zhang2021backdoor} and BadImplant  \cite{khan2026multi} for graph classification. To evaluate the robustness for every attack in node classification, we apply four state-of-the-art defense methods: Prune \cite{dai2023unnoticeable}, Prune+LD \cite{dai2023unnoticeable}, Outlier Detection (OD) \cite{zhang2024rethinking}, and RIGBD defense \cite{zhang2024robustness}. On the other hand, we employ Randomized Smoothing \cite{cohen2019certified} and Fine Pruning \cite{liu2018fine} defense for graph classification tasks. 


\noindent{\textbf{Evaluation Protocol.}}
We follow similar setups as UGBA and EUMC for node classification and BadImplant for graph classification. To demonstrate the transferability of \textit{BadGNN}, we use GCN, GAT and GraphSAGE as non-surrogate models. For node classification, we adopt a 30/20/50 train/test/unlabeled split, using half of the test nodes to evaluate ASR and the remainder for CA. For graph classification, we use an 80/20 train/test split.

\begin{figure*}[t]
\centering
\begin{subfigure}{0.235\textwidth}
    \centering
    \includegraphics[width=\textwidth]{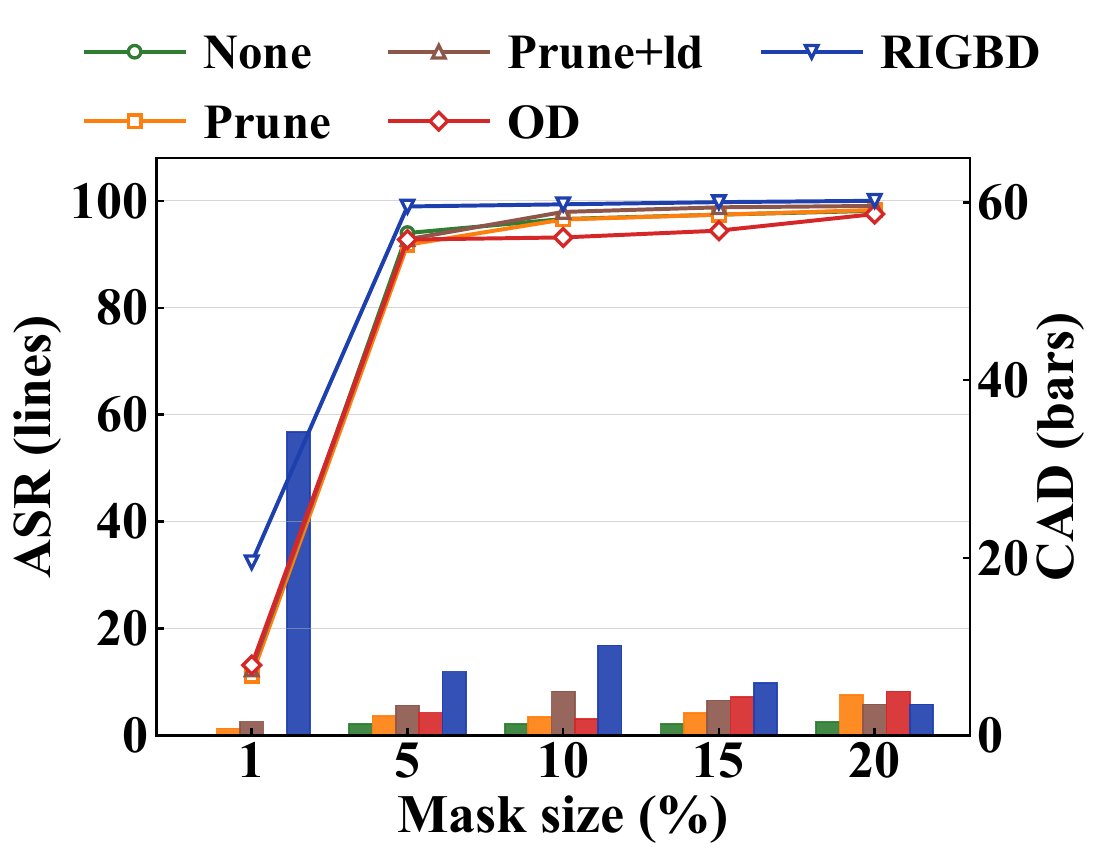}
\end{subfigure}\hfill
\begin{subfigure}{0.235\textwidth}
    \centering
    \includegraphics[width=\textwidth]{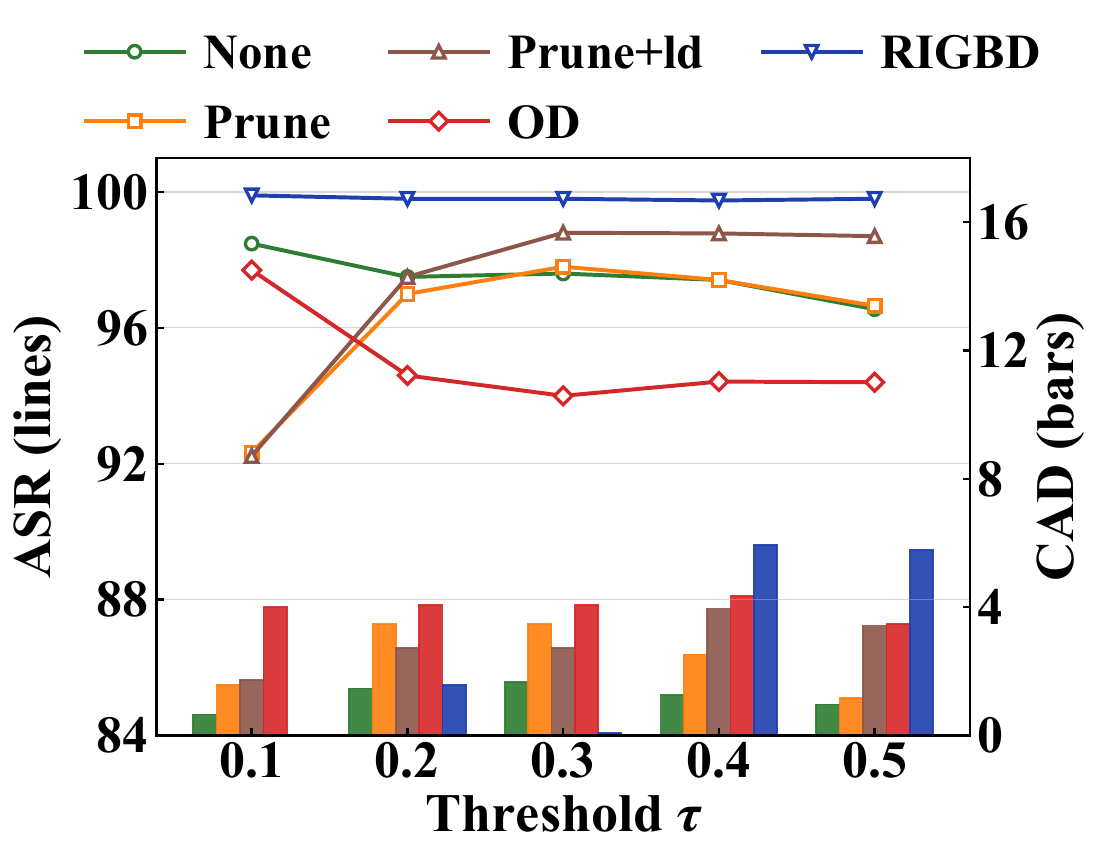}
\end{subfigure}\hfill
\begin{subfigure}{0.235\textwidth}
    \centering
    \includegraphics[width=\textwidth]{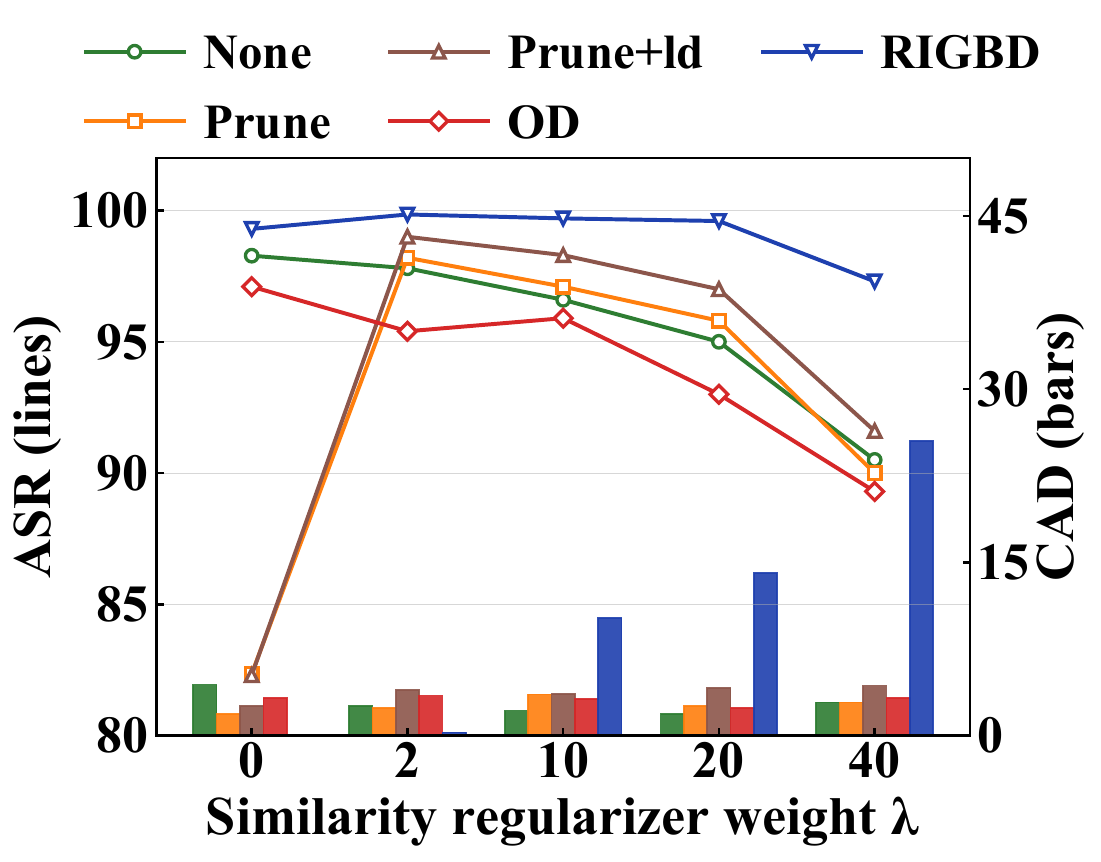}
\end{subfigure}\hfill
\begin{subfigure}{0.235\textwidth}
    \centering
    \includegraphics[width=\textwidth]{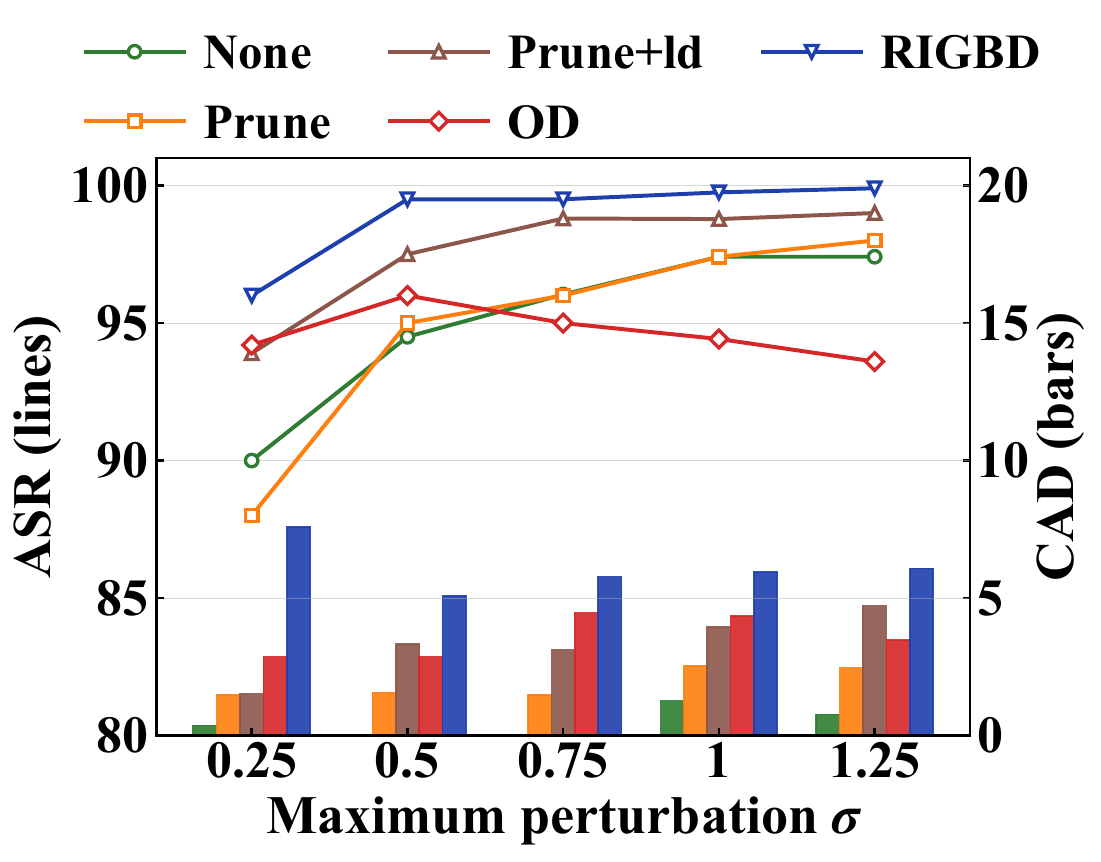}
\end{subfigure}
\caption{Impact of different parameters on Pubmed}
\label{fig:pubmed_hypermarameters}
\end{figure*}

\begin{figure}[t]
    \centering
    \includegraphics[width=0.74\linewidth]{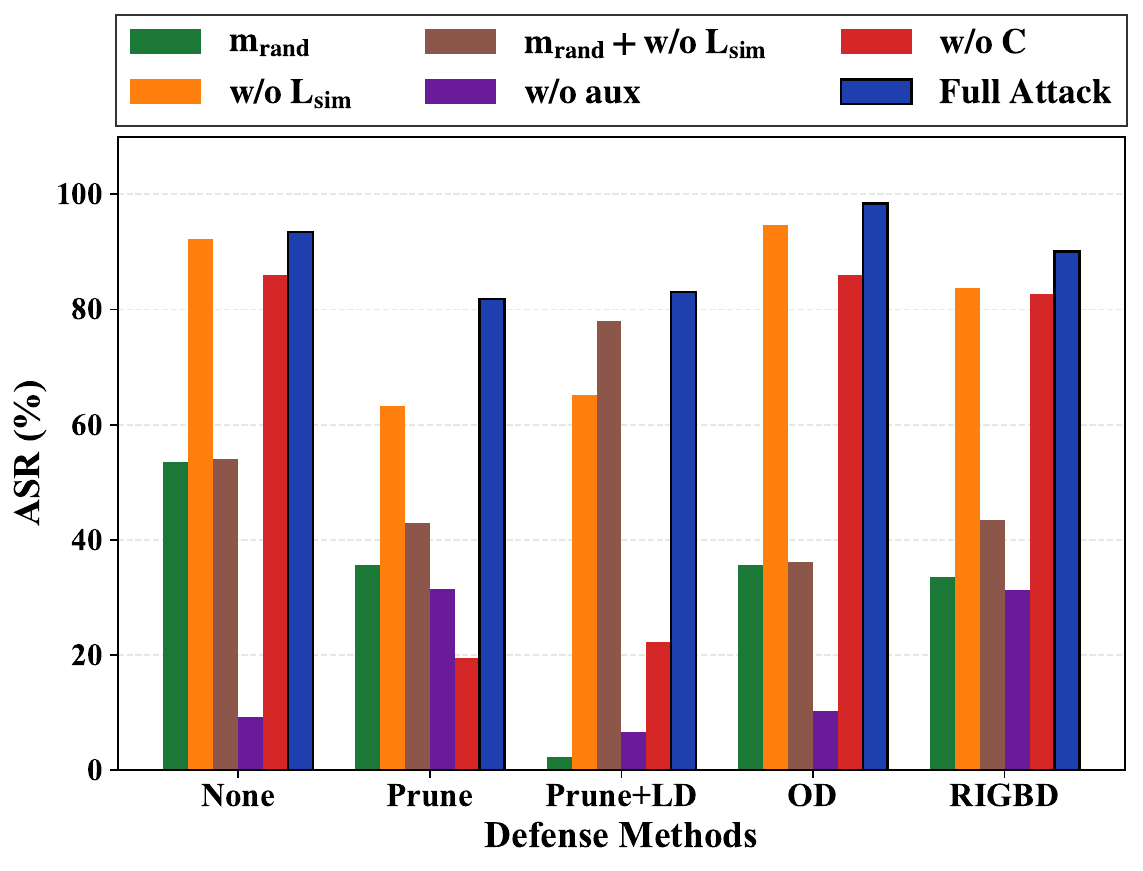}
    \caption{\textit{BadGNN} ASR (\%) under different configurations}
    \label{fig:abalation-flick}
\end{figure}

\subsection{Experimental Results}

\noindent \textbf{Implementation Details.} We use a 2-layer GCN model as the surrogate model for node classification, while using 5-layer GCN model for graph classification. We use hidden dimension, hidden \& latent dimension in \(f_g\), \(\rho_a\), \(m_o\), \(m_s\) and \(m_z\) as 128, 128, 64, 0.8, 2/7, 4/7, 1/7 respectively. For other baseline attacks, we use the hyperparameter settings reported in their original publications. Additional implementation details and hyperparameters are provided in the Appendix.


\noindent{\textbf{Attack Results}}: Table \ref{tab:defense_results_final} summarizes the results averaged over three target GNN architectures: GCN, GAT, and GraphSAGE. The detailed results of each GNN model are further provided in the Appendix. Overall, \textit{BadGNN} consistently achieves high ASR while maintaining competitive clean accuracy across all evaluated datasets. Without defense applied, \textit{BadGNN} exceeds 95\% on all the datasets except for Flickr and OGB-arxiv, with only marginal clean accuracy degradation. On those two datasets, \textit{BadGNN} achieves ASR over 82\%, well above other baselines. \textit{BadGNN} remains consistent under all evaluated defenses, achieving high ASR even when defense methods affects clean accuracy of the model. 

When compared to existing backdoor attack methods, our framework demonstrates superior performance across diverse datasets and defense settings. SBA, GTA, UGBA, and DPGBA were unable to generalize in multi-target settings, resulting in  substantially lower ASR. EUMC, despite its class-wise trigger pool, results either reduced ASR or decreased CA on most of the datasets. Notably, EUMC's ASR drops significantly under RIGBD defense, decreasing approximately 15-60\% across different datasets, whereas \textit{BadGNN} consistently achieves robust attack performance under the same defense setting.

Table \ref{tab:graph_classification_avg} shows that \textit{BadGNN} also generalizes well in graph classification, achieving ASR above 98\% across all the datasets. Under Randomized Smoothing and Fine Pruning, \textit{BadGNN} retains its effectiveness with marginal ASR drop. Besides, \textit{BadGNN} outperforms two counterparts for the majority of evaluated results. 

\subsection{Ablation Study}
To analyze the contribution of individual components of \textit{BadGNN}, we conduct a comprehensive ablation study on the Flickr dataset using GCN under all five defense settings. We evaluate five degraded variants of the full attack: (i)~\textbf{random mask} ($m_{\text{rand}}$), which replaces the gradient-based adaptive mask with random binary mask; (ii)~\textbf{without similarity regularization $\mathcal{L}_{\text{sim}}$} (w/o $\mathcal{L}_{\text{sim}}$); (iii)~\textbf{random mask + w/o $\mathcal{L}_{\text{sim}}$}; (iv)~\textbf{without auxiliary graph} (w/o aux); and (v)~\textbf{without clamping} (w/o $\mathcal{C}$). The results are shown in Figure \ref{fig:abalation-flick}.

The full \textit{BadGNN} consistently achieves the highest ASR across all configurations, confirming that each component contributes significantly. Replacing the adaptive mask with random mask causes a noticeable ASR drop whereas  similarity regularization is essential for evading defense strategies, without which ASR under Prune, Prune+LD defenses drops substantially. Among all variants, removing the class-conditional auxiliary graph (w/o aux) causes the largest performance degradation across every setting, validating its role in multi-target trigger generation. Finally, clamping has limited impact without defense, but significantly improves robustness against defense methods. 

\subsection{Impact of Hyperparameters}
We examine the sensitivity of \textit{BadGNN} to four key hyperparameters: mask size (\(m_p\)), similarity threshold (\(\tau\)), similarity regularization weight (\(\lambda\)) and maximum perturbation (\(\sigma\)). Figure \ref{fig:pubmed_hypermarameters} reports the results (ASR and Clean accuracy drop (CAD)) on the Pubmed dataset, while analogous studies on MNIST and Facebook are provided in the Appendix. ASR rises sharply as the mask size increases from 1\% to 5\%. Low \(\tau\) and \(\lambda\) maximizes undefended ASR but sacrifices robustness against Prune and Prune+LD; while a moderate operating point balances effectiveness and stealthiness across all defenses. ASR increases monotonically with \(\sigma\) under no defense but degrades under OD once perturbations deviate too far from the clean distribution.

\section{Conclusion}\label{sec:con}
In this work, we introduce \textit{BadGNN}, a graph backdoor attack framework for both node and graph classification. Through preliminary analysis, we identify the limitations of prior works and address them with a novel attack that solely perturbs node features without modifying graph topology. With the integration of multi-class-conditional trigger generation with gradient-based mask, \textit{BadGNN} produces adaptive and target-aware node-feature perturbations conditioned on local structural context, thereby achieving strong attack effectiveness while remaining resilient against defenses. Extensive experiments across diverse datasets, GNN models, and defenses demonstrate the superiority of our proposed \textit{BadGNN} over existing state-of-the -art attacks methods.




\section*{Acknowledgments}

This work was supported by the National Science Foundation under Grant ECCS-2347602.

\bibliography{aaai2027}


\section*{Appendix}
\vspace{5mm}
\section{Algorithm}
Algorithm \ref{alg:training} summarizes the complete training procedure of \textit{BadGNN}.

\begin{algorithm}[ht]
\caption{\textit{BadGNN}}
\label{alg:training}
\begin{algorithmic}[1]
\Require Original graph G, threshold $\tau$, similarity regularizer weight $\lambda$, loss balancing weight $\alpha$, maximum perturbation $\sigma$
\Ensure Multi class conditional Trigger generator $f_g$, surrogate classifier model $f_s$

\State Randomly initialize $\theta_g$ and $\theta_s$ for  $f_g$ and $f_s$
\State \textbf{Stage 1: Bi-level Optimization}
\While {Not converged}
    \State Randomly set target labels $\by_t$ with $y_t^i \neq y_i$ for target nodes \(V_p\).
    \State Prepare sample or input: $k$-hop subgraphs g
    \State Generate adaptive mask: $m \leftarrow M(g,f_s,y_t)$
    \State Generate trigger patterns: $\delta_g \leftarrow f_g(g, y_t)$
    \State $\tilde{\bX} \leftarrow C\big(R_{if}(\bX + (\delta_{g} \odot m) \cdot \sigma),\; X_{min},\; X_{max}\big)$
    \State Update $\theta_g$ by $\nabla_{\theta_g}\, \calL_{\text{trig}}$  based on Eq. 17 of the main paper

    \State Compute $m, \delta_g,\tilde{\bX}$ using the updated $f_g$
    \State Update $\theta_s$ by $\nabla_{\theta_s}\, \calL_{\text{cls}}$ based on Eq. 18 of the main paper
   
\EndWhile
\State Freeze $\theta_g$
\State \textbf{Stage 2: Only Classifier Training}
\While {Not converged}
    \State $m \leftarrow M(g,f_s,y_t)$
    \State $\delta_g \leftarrow f_g(g, y_t)$
    \State $\tilde{\bX} \leftarrow C\big(R_{if}(\bX + (\delta_{g} \odot m) \cdot \sigma),\; X_{min},\; X_{max}\big)$
    \State Update $\theta_s$ by $\nabla_{\theta_s}\, \calL_{\text{cls}}^{\,\text{}}$ based on Eq. 18 of the main paper
\EndWhile

\State \Return $f_g$,\; $f_s$
\end{algorithmic}
\end{algorithm}

\section{Dataset statistics}
The statistics of the node classification and graph classification datasets used in this work are presented in Table \ref{tab:dataset_statistics_node} and \ref{tab:dataset_statistics_graph} respectively.

\begin{table}[ht]
\centering
\small
\setlength{\tabcolsep}{1.4mm}
\footnotesize
\begin{tabular}{lccccc}
\hline 
\textbf{Dataset} & \textbf{\#Graphs} & \textbf{\# Nodes} & \textbf{\#Edges} & \textbf{\#Feat.} & \textbf{\#Class} \\
\hline 
Cora       & 1 & 2,708    & 5,429     & 1,433 & 7  \\
Citeseer   & 1 & 3,327    & 4,732     & 3,703 & 6  \\
Pubmed     & 1 & 19,717   & 44,338    & 500   & 3  \\
Facebook   & 1 & 22,470   & 342,004   & 128   & 4  \\
Flickr     & 1 & 89,250   & 899,756   & 500   & 7  \\
D-Europe   & 1 & 28,281   & 185,504   & 128   & 2  \\
OGB-arxiv  & 1 & 169,343  & 1,166,243 & 128   & 40 \\
\hline
\end{tabular}
\caption{Dataset Statistics (node classification)}
\label{tab:dataset_statistics_node}
\end{table}

\begin{table}[ht]
\centering
\small
\setlength{\tabcolsep}{0.7mm}
\footnotesize
\begin{tabular}{lccccc}
\hline 
\textbf{Dataset} & \textbf{\#Graphs} & \textbf{\#Avg. nodes} & \textbf{\#Avg. edges} & \textbf{\#Feat.} & \textbf{\#Class} \\
\hline 
NCI1       & 4,110  & 29.9   & 32.3    & 37 & 2  \\
MNIST      & 60,000 & 75.0   & 1,393.0 & 3  & 10 \\
CIFAR10    & 60,000 & 117.6  & 941.2   & 5  & 10 \\
ENZYMES    & 600    & 32.63  & 62.14   & 3  & 6  \\
\hline
\end{tabular}
\caption{Dataset Statistics (graph classification)}
\label{tab:dataset_statistics_graph}
\end{table}

\section{Additional implementation details}
All experiments are conducted on two NVIDIA RTX 6000 Ada GPUs. The attack hyperparameters were determined through extensive empirical evaluation, and the selected values for each dataset are listed in Table \ref{tab:hyperparams}. We use a poisoning ratio of 30\% with respect to the training set. 

In the defense setting, pruning threshold of Prune and Prune+LD defense is set to remove 10\% of the most dissimilar edges, while 3\% of nodes are detected as target nodes and cut down from the graph for OD defense. The malicious node detection ratio in RIGBD is selected to maintain acceptable clean accuracy (CA) while reducing ASR and is set to 20\%, 20\%, 20\%, 20\%, 10\%, 20\%, and 5\% for Cora, Citeseer, Pubmed, Facebook, Flickr, Deezer-Europe, and OGB-arxiv respectively. On evaluating graph classification, we use 50 samples with a standard deviation of 0.1 for Randomized Smoothing, while we use 5\% clean data for Fine-tuning and identify the 3\% neurons that will be pruned from the malicious model for Fine Pruning. 

\begin{table}[ht]
\centering
\small
\setlength{\tabcolsep}{3.7mm}
\begin{tabular}{lcccc}
\hline
Dataset & $m_p$ & $\sigma$ & $\tau$ & $\lambda$ \\ 
\hline
Cora           & 0.10 & 1.00 & 0.50 & 5 \\ 
Citeseer       & 0.10 & 1.00 & 0.50 & 5 \\ 
Pubmed         & 0.15 & 1.00 & 0.40 & 5 \\
Facebook       & 0.15 & 0.40 & 0.25 & 2 \\
Flickr         & 0.40 & 0.10 & 0.50 & 10 \\
D-Europe       & 0.20 & 0.20 & 0.15 & 5 \\
OGB-arxiv      & 0.80 & 0.25 & 0.85 & 8 \\
NCI1           & 0.30 & 1.00 & 0.30 & 2 \\
MNIST          & 0.30 & 0.30 & 0.30 & 2 \\
CIFAR10       & 0.25 & 0.25 & 0.50 & 5 \\
ENXYMES        & 0.30 & 1.00 & 0.10 & 0.5 \\
\hline
\end{tabular}
\caption{Hyperparameter settings}
\label{tab:hyperparams}
\end{table}


\begin{figure*}[t]
\centering
\begin{tabular}{cccc}

    \begin{subfigure}{0.24\textwidth}
        \centering
        \includegraphics[width=\textwidth]{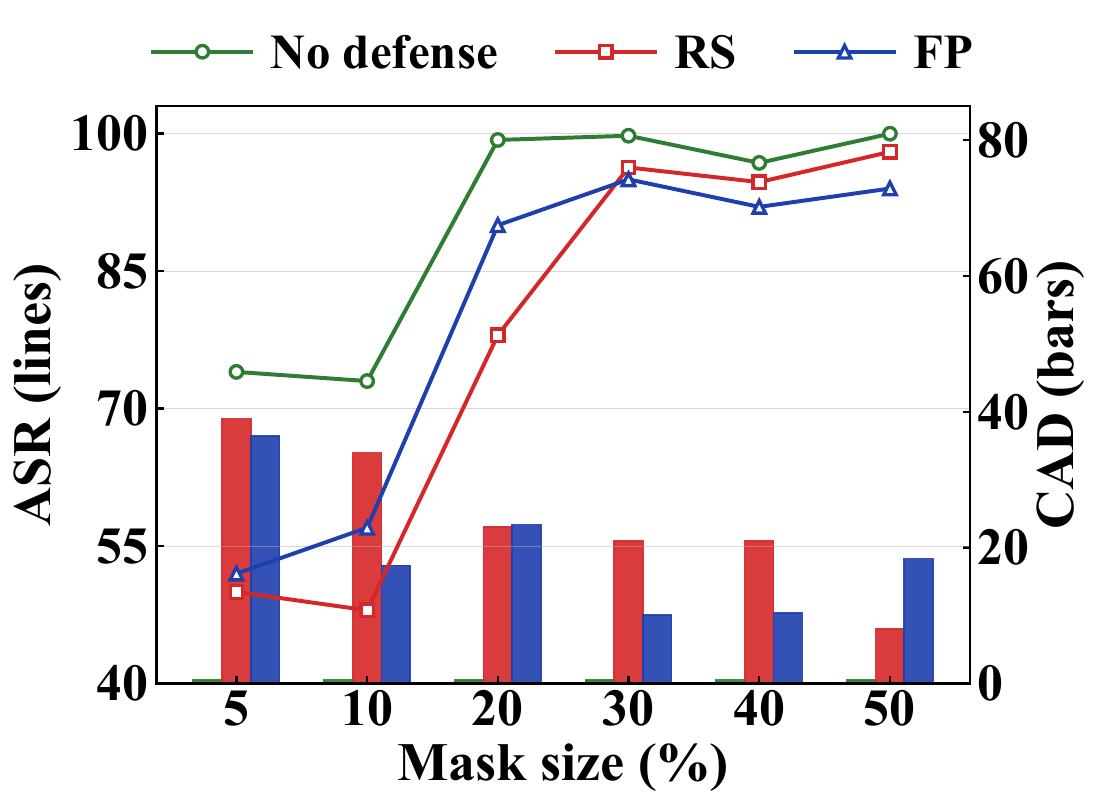}
        \label{fig:mnist_mask}
    \end{subfigure}
    \hspace*{1mm}

    \begin{subfigure}{0.24\textwidth}
        \centering
        \includegraphics[width=\textwidth]{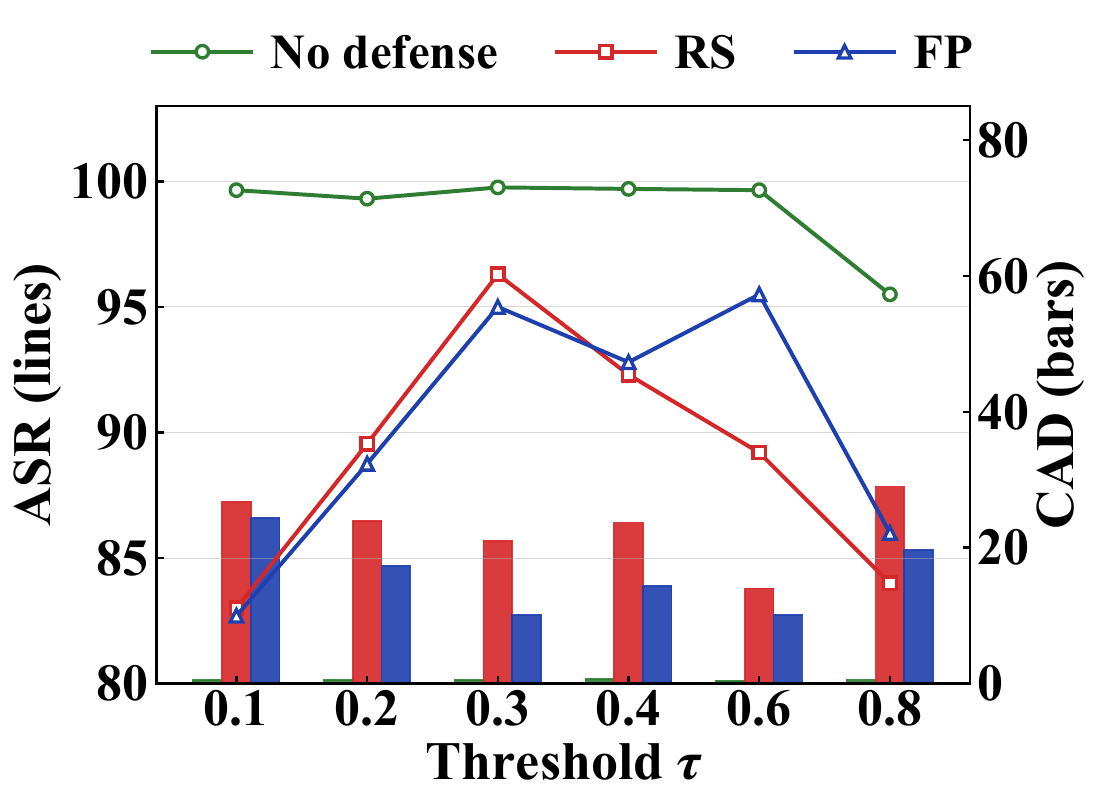}
        \label{fig:mnist_tau}
    \end{subfigure} 
    \hspace*{1mm}
    
    \begin{subfigure}{0.24\textwidth}
        \centering
        \includegraphics[width=\textwidth]{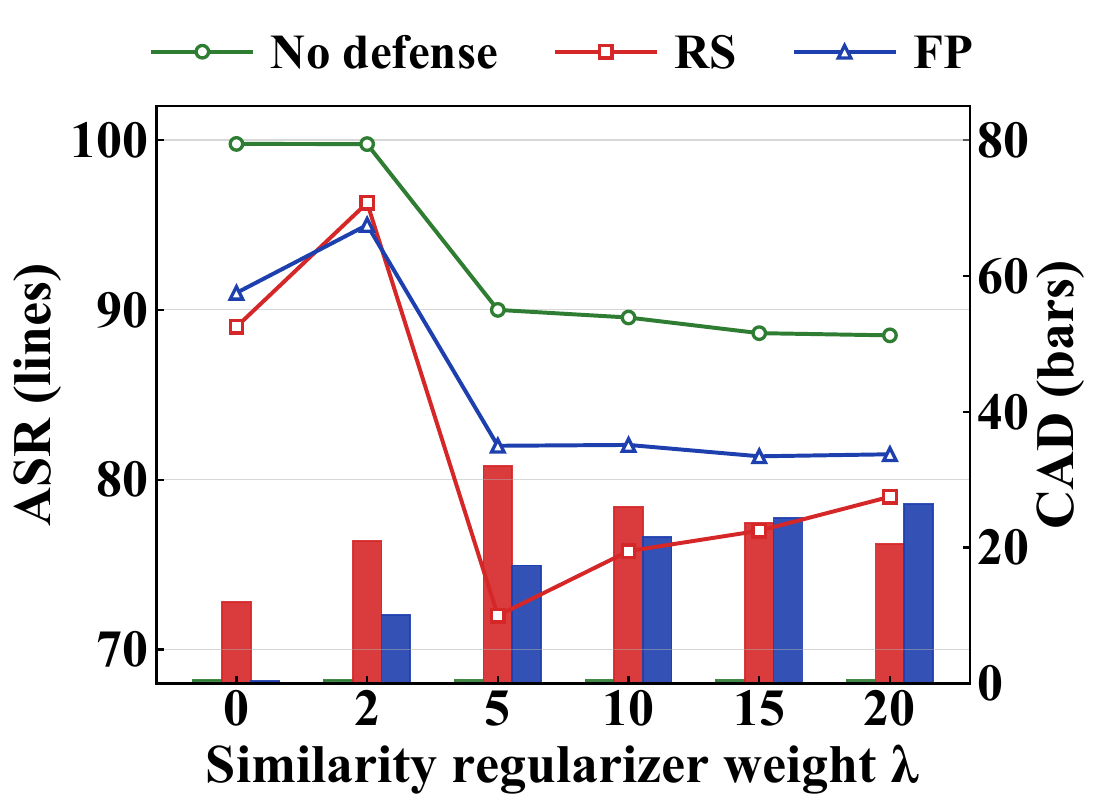}
        \label{fig:mnist_lambda}
    \end{subfigure} 
    \hspace*{1mm}
    
    \begin{subfigure}{0.24\textwidth}
        \centering
        \includegraphics[width=\textwidth]{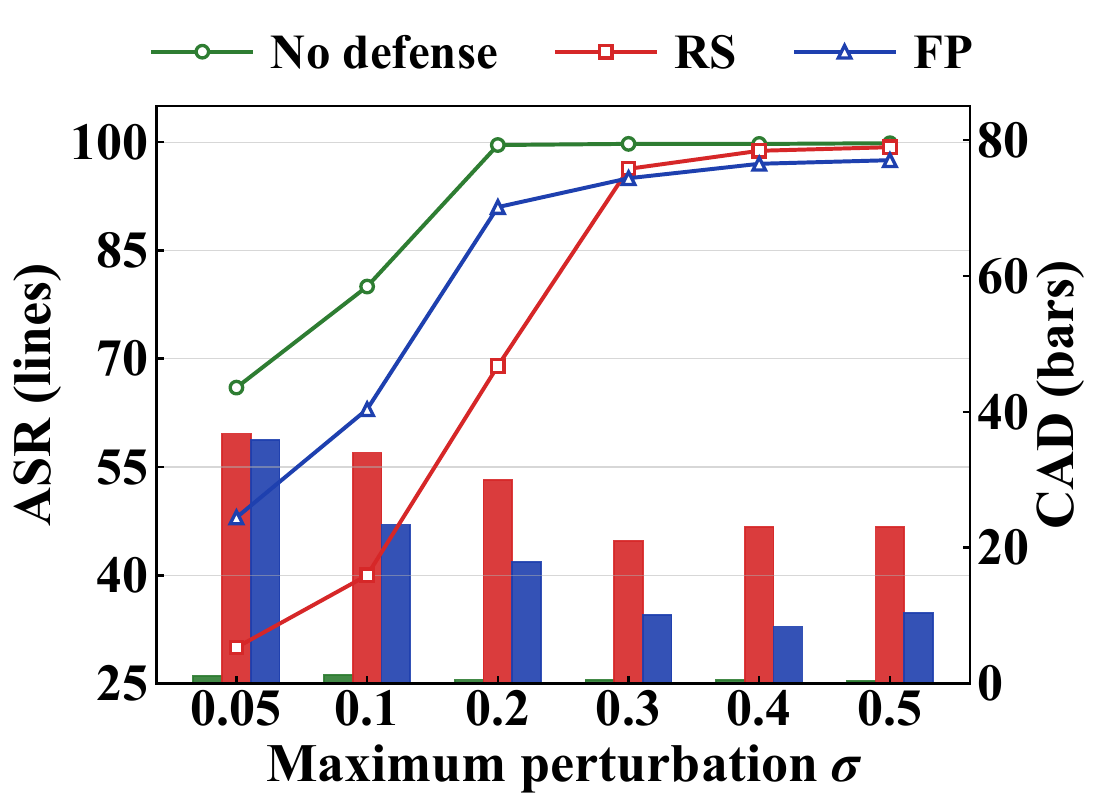}
        \label{fig:mnist_sigma}
    \end{subfigure}

\end{tabular}
\caption{Impact of different parameters on MNIST}
\label{fig:mnist_parameters}
\end{figure*}


\begin{figure*}[t]
\centering
\begin{tabular}{cccc}

    \begin{subfigure}{0.24\textwidth}
        \centering
        \includegraphics[width=\textwidth]{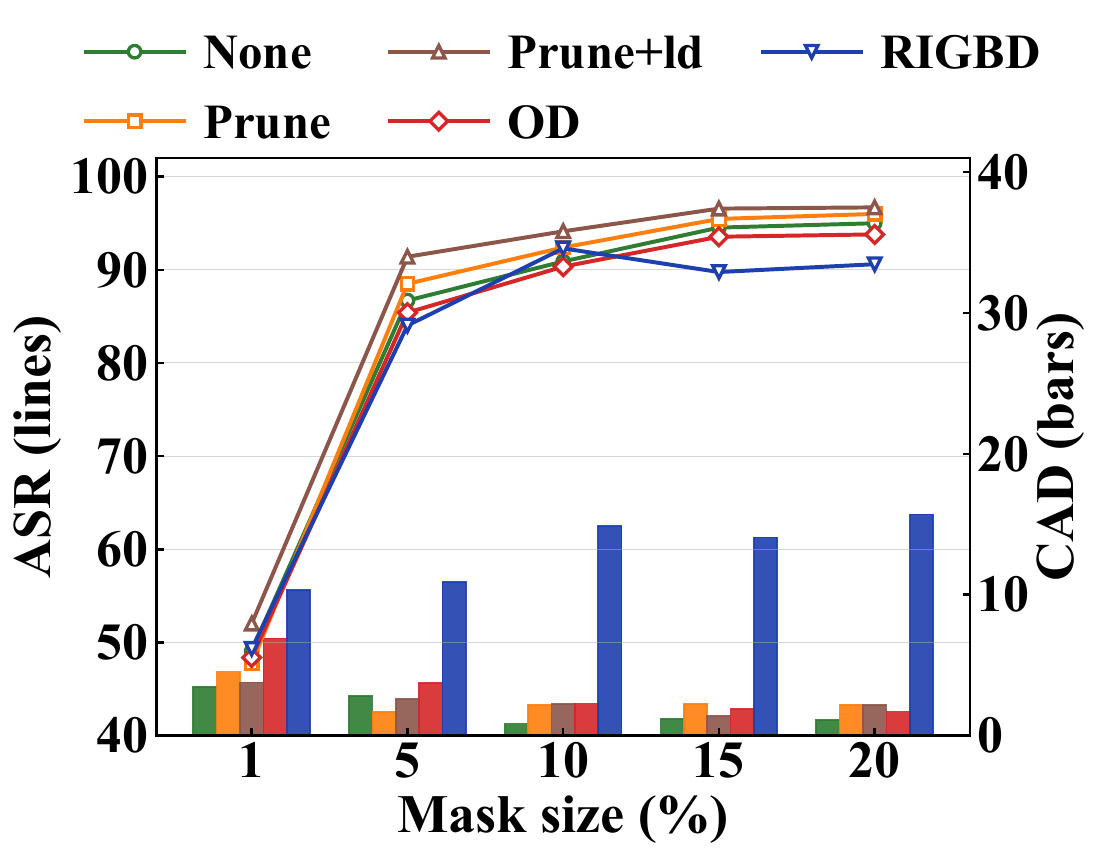}
        \label{fig:fb_mask}
    \end{subfigure}
    \hspace*{1mm}

    \begin{subfigure}{0.24\textwidth}
        \centering
        \includegraphics[width=\textwidth]{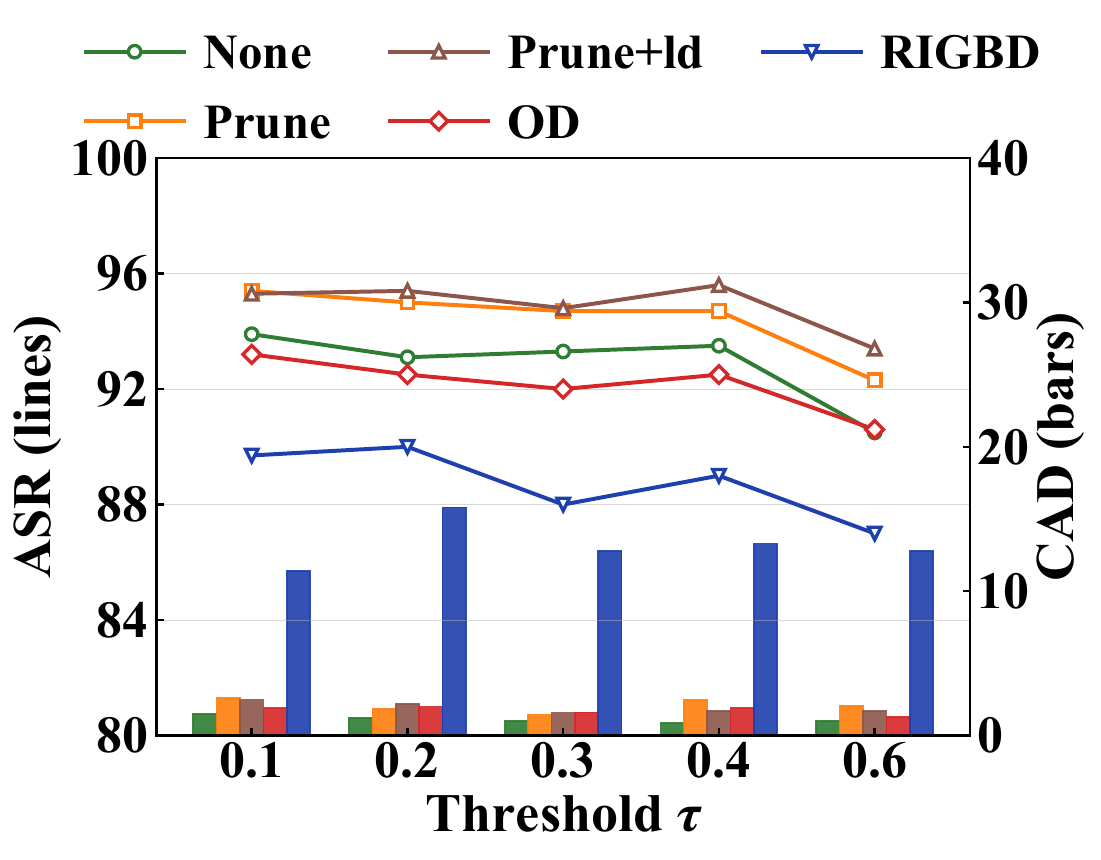}
        \label{fig:fb_tau}
    \end{subfigure} 
    \hspace*{1mm}
    
    \begin{subfigure}{0.24\textwidth}
        \centering
        \includegraphics[width=\textwidth]{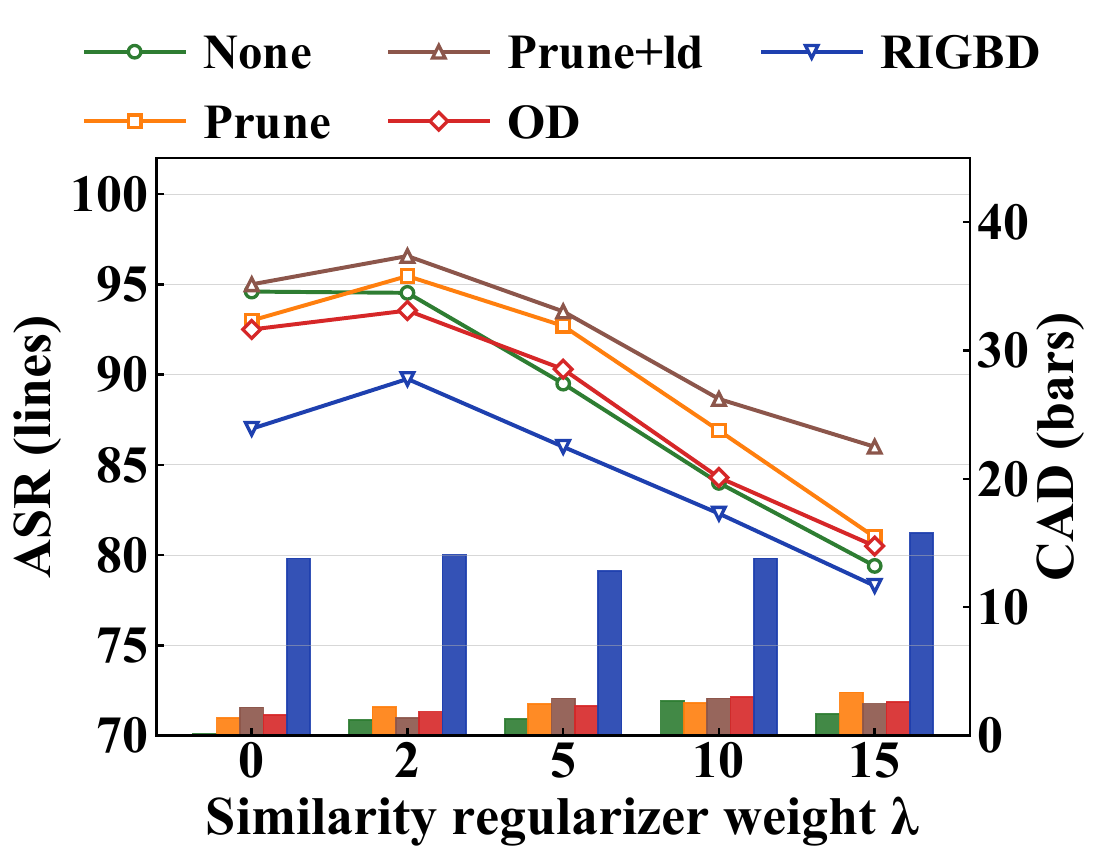}
        \label{fig:fb_lambda}
    \end{subfigure} 
    \hspace*{1mm}
    
    \begin{subfigure}{0.24\textwidth}
        \centering
        \includegraphics[width=\textwidth]{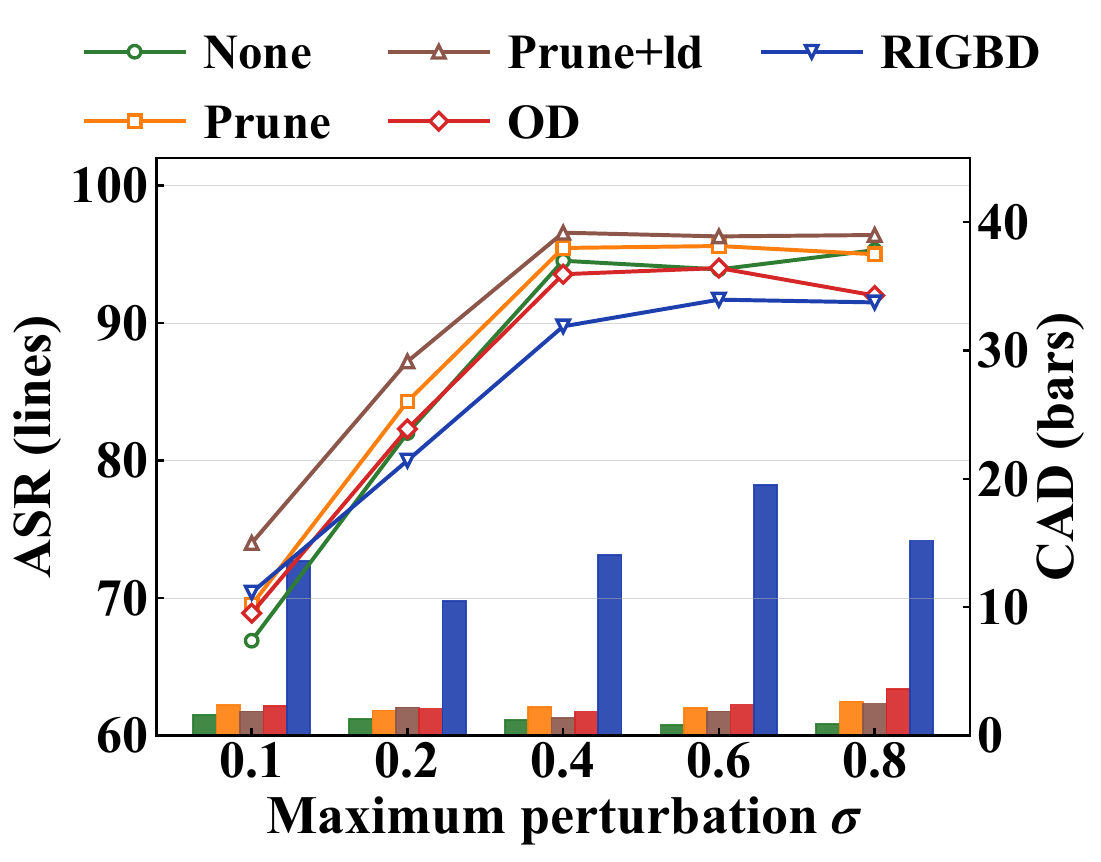}
        \label{fig:fb_sigma}
    \end{subfigure}

\end{tabular}
\caption{Impact of different parameters on Facebook}
\label{fig:facebook_parameters}
\end{figure*}

\section{More experimental results} \label{detailed_experiment}
We present the detailed experimental results in Table \ref{tab:defense_results_gcn} and \ref{tab:graph_classification_gcn} on GCN, Table \ref{tab:defense_results_gat} and \ref{tab:graph_classification_gat} on GAT, and Table \ref{tab:defense_results_graphsage} and \ref{tab:graph_classification_graphsage} on GraphSAGE model. The results consistently demonstrate that \textit{BadGNN} achieves superior attack performance while maintaining high clean accuracy across all evaluated datasets.

\begin{table*}[t]
\centering
\small
\setlength{\tabcolsep}{1.85mm}
\begin{tabular}{c c c c c c c c c}
\hline
Dataset & Defense & Clean & SBA & GTA & UGBA & DPGBA & EUMC & \textbf{\textit{BadGNN} (Ours)} \\
\hline
 
\multirow{5}{*}{Cora} & None & 87.08 & 3.10 $|$ 83.26 & 10.85 $|$ 81.33 & 11.14 $|$ 85.04 & 13.65 $|$ 84.44 & 93.28 $|$ 34.72 & \textbf{98.89 $|$ 84.87} \\
& Prune & 86.72 & 3.03 $|$ 82.22 & 3.32 $|$ 82.74 & 11.51 $|$ 80.37 & 5.17 $|$ 76.67 & 81.14 $|$ 35.28 & \textbf{99.26 $|$ 85.98} \\
& Prune+LD & 85.24 & 3.54 $|$ 81.11 & 3.03 $|$ 81.19 & 11.73 $|$ 81.78 & 12.55 $|$ 33.70 & 90.41 $|$ 34.44 & \textbf{98.89 $|$ 85.61} \\
& OD & 85.98 & 4.13 $|$ 83.85 & 11.66 $|$ 82.37 & 11.73 $|$ 84.59 & 13.65 $|$ 82.59 & 95.64 $|$ 34.63 & \textbf{98.15 $|$ 83.03} \\
& RIGBD & 85.61 & 3.46 $|$ 78.22 & 10.85 $|$ 75.00 & 18.75 $|$ 77.33 & 11.44 $|$ 77.78 & 51.69 $|$ 60.65 & \textbf{97.79 $|$ 85.24} \\
\hline
 
\multirow{5}{*}{Citeseer} & None & 73.57 & 5.83 $|$ 74.52 & 15.43 $|$ 72.05 & 13.21 $|$ 74.16 & 10.21 $|$ 74.40 & 89.25 $|$ 48.19 & \textbf{95.80 $|$ 74.77} \\
& Prune & 73.57 & 5.53 $|$ 74.82 & 5.34 $|$ 73.86 & 12.37 $|$ 75.30 & 4.50 $|$ 75.00 & 82.02 $|$ 50.53 & \textbf{95.20 $|$ 74.77} \\
& Prune+LD & 73.27 & 5.17 $|$ 75.00 & 5.22 $|$ 75.12 & 13.81 $|$ 75.00 & 10.51 $|$ 57.53 & 82.24 $|$ 47.67 & \textbf{94.89 $|$ 73.27} \\
& OD & 72.67 & 5.59 $|$ 74.64 & 14.11 $|$ 74.10 & 11.17 $|$ 74.28 & 13.21 $|$ 75.30 & 89.65 $|$ 50.90 & \textbf{94.29 $|$ 72.97} \\
& RIGBD & 72.07 & 7.38 $|$ 65.36 & 14.30 $|$ 63.98 & 15.62 $|$ 66.08 & 14.11 $|$ 65.36 & 67.32 $|$ 66.11 & \textbf{94.50 $|$ 72.67} \\
\hline
 
\multirow{5}{*}{Pubmed} & None & 86.87 & 8.21 $|$ 84.96 & 35.95 $|$ 85.08 & 39.47 $|$ 85.20 & 36.00 $|$ 84.73 & 97.95 $|$ 74.56 & \textbf{97.41 $|$ 85.60} \\
& Prune & 87.47 & 6.82 $|$ 85.08 & 6.91 $|$ 85.27 & 38.72 $|$ 84.32 & 6.34 $|$ 85.03 & 97.88 $|$ 75.42 & \textbf{97.41 $|$ 84.94} \\
& Prune+LD & 87.73 & 6.79 $|$ 85.04 & 6.40 $|$ 84.89 & 41.05 $|$ 85.47 & 9.84 $|$ 81.74 & 97.98 $|$ 75.89 & \textbf{98.78 $|$ 83.77} \\
& OD & 87.07 & 8.10 $|$ 85.25 & 34.26 $|$ 85.33 & 34.92 $|$ 85.41 & 20.69 $|$ 85.08 & 97.86 $|$ 75.10 & \textbf{94.42 $|$ 82.71} \\
& RIGBD & 80.08 & 10.95 $|$ 77.72 & 26.56 $|$ 77.64 & 30.08 $|$ 78.57 & 16.94 $|$ 78.34 & 58.59 $|$ 70.37 & \textbf{99.75 $|$ 74.14} \\
\hline
 
\multirow{5}{*}{Facebook} & None & 90.30 & 3.40 $|$ 90.64 & 20.28 $|$ 90.53 & 16.26 $|$ 90.74 & 19.09 $|$ 90.08 & 85.66 $|$ 87.38 & \textbf{94.53 $|$ 89.10} \\
& Prune & 89.36 & 3.93 $|$ 90.11 & 4.78 $|$ 90.26 & 17.45 $|$ 87.34 & 7.83 $|$ 87.14 & 84.47 $|$ 87.32 & \textbf{95.46 $|$ 87.14} \\
& Prune+LD & 87.49 & 4.31 $|$ 89.73 & 4.66 $|$ 89.85 & 16.91 $|$ 89.72 & 13.35 $|$ 64.71 & 84.64 $|$ 87.59 & \textbf{96.57 $|$ 86.11} \\
& OD & 90.61 & 3.28 $|$ 90.87 & 18.77 $|$ 90.74 & 18.06 $|$ 90.63 & 18.47 $|$ 90.34 & 85.49 $|$ 87.63 & \textbf{93.55 $|$ 88.74} \\
& RIGBD & 79.80 & 7.87 $|$ 76.18 & 12.94 $|$ 76.71 & 16.72 $|$ 77.37 & 19.40 $|$ 76.55 & 69.94 $|$ 86.40 & \textbf{90.34 $|$ 65.73} \\
\hline
 
\multirow{5}{*}{Flickr} & None & 50.17 & 8.45 $|$ 45.04 & 12.48 $|$ 45.04 & 9.67 $|$ 42.39 & 7.93 $|$ 44.68 & 99.14 $|$ 40.29 & \textbf{93.45 $|$ 44.89} \\
& Prune & 50.79 & 9.09 $|$ 42.40 & 8.91 $|$ 42.69 & 15.05 $|$ 44.12 & 8.18 $|$ 40.46 & 99.22 $|$ 40.26 & \textbf{81.83 $|$ 48.73} \\
& Prune+LD & 50.63 & 8.70 $|$ 44.80 & 8.63 $|$ 44.91 & 11.95 $|$ 40.91 & 12.78 $|$ 27.57 & 56.88 $|$ 39.90 & \textbf{83.08 $|$ 48.02} \\
& OD & 50.57 & 9.15 $|$ 41.54 & 9.19 $|$ 42.16 & 9.25 $|$ 41.30 & 8.41 $|$ 42.22 & 99.21 $|$ 40.25 & \textbf{98.44 $|$ 25.92} \\
& RIGBD & 49.21 & 10.85 $|$ 37.76 & 12.36 $|$ 35.90 & 9.46 $|$ 41.25 & 11.24 $|$ 34.30 & 7.97 $|$ 40.25 & \textbf{90.05 $|$ 25.90} \\
\hline
 
\multirow{5}{*}{D-Europe} & None & 63.86 & 39.28 $|$ 62.63 & 52.64 $|$ 62.64 & 45.16 $|$ 62.48 & 47.31 $|$ 62.27 & 98.48 $|$ 62.03 & \textbf{99.47 $|$ 62.80} \\
& Prune & 64.14 & 40.18 $|$ 61.65 & 42.82 $|$ 62.24 & 42.99 $|$ 60.84 & 34.44 $|$ 61.78 & 87.86 $|$ 61.78 & \textbf{99.36 $|$ 64.00} \\
& Prune+LD & 63.47 & 39.92 $|$ 61.10 & 41.70 $|$ 61.32 & 41.41 $|$ 62.07 & 40.31 $|$ 58.45 & 87.94 $|$ 61.90 & \textbf{99.47 $|$ 62.62} \\
& OD & 64.32 & 39.19 $|$ 62.22 & 52.81 $|$ 62.21 & 44.73 $|$ 62.18 & 47.91 $|$ 62.20 & 98.58 $|$ 61.31 & \textbf{98.59 $|$ 60.11} \\
& RIGBD & 52.65 & 48.02 $|$ 53.68 & 45.17 $|$ 54.35 & 44.42 $|$ 56.07 & 44.63 $|$ 56.22 & 88.37 $|$ 59.36 & \textbf{99.61 $|$ 56.12} \\
\hline
 
\multirow{5}{*}{OGB-arxiv} & None & 66.04 & 0.86 $|$ 64.32 & 0.97 $|$ 64.72 & 1.44 $|$ 65.53 & 1.25 $|$ 65.07 & 62.77 $|$ 63.22 & \textbf{61.68 $|$ 61.56} \\
& Prune & 64.89 & 0.98 $|$ 62.72 & 0.90 $|$ 62.78 & 1.41 $|$ 64.52 & 1.03 $|$ 63.30 & 43.57 $|$ 62.88 & \textbf{55.87 $|$ 57.87} \\
& Prune+LD & 58.00 & 0.98 $|$ 63.48 & 0.94 $|$ 63.69 & 1.41 $|$ 63.72 & 1.01 $|$ 63.49 & 49.04 $|$ 63.30 & \textbf{63.09 $|$ 59.43} \\
& OD & 65.80 & 0.88 $|$ 63.39 & 2.41 $|$ 64.34 & 2.06 $|$ 64.90 & 1.08 $|$ 64.35 & 63.24 $|$ 63.65 & \textbf{62.67 $|$ 60.96} \\
& RIGBD & 63.61 & 0.90 $|$ 62.70 & 0.90 $|$ 62.56 & 2.03 $|$ 62.90 & 1.10 $|$ 62.14 & 46.74 $|$ 61.93 & \textbf{60.81 $|$ 57.12} \\
\hline
 
\end{tabular}
\caption{Backdoor attack results on node classification using GCN (ASR (\%) $|$ CA (\%)).}
\label{tab:defense_results_gcn}
\end{table*}

\begin{table}[t]
\centering
\small
\setlength{\tabcolsep}{0.75mm}
\begin{tabular}{c c c c c c}
\hline
Dataset & Defense & Clean & SBA & BadImplant & \textbf{\textit{BadGNN}} \\
\hline

\multirow{3}{*}{NCI1}
 & None & 82.8 & 99.9 $|$ 81.4 & 99.4 $|$ 82.4 & \textbf{100 $|$ 84.2} \\
 & RS         & 50.5 & 97.8 $|$ 49.6 & 98.2 $|$ 52.6 & \textbf{99.6 $|$ 48.3} \\
 & FP         & 79.4 & 98.8 $|$ 79.8 & 98.8 $|$ 80.2 & \textbf{100 $|$ 73.3} \\
\hline

\multirow{3}{*}{MNIST}
 & None & 89.9 & 72.9 $|$ 82.4 & 99.8 $|$ 84.8 & \textbf{99.0 $|$ 89.3} \\
 & RS         & 88.9 & 71.6 $|$ 81.2 & 96.6 $|$ 83.4 & \textbf{98.5 $|$ 86.7} \\
 & FP         & 74.4 & 38.6 $|$ 53.6 & 75.2 $|$ 88.3 & \textbf{75.2 $|$ 35.2} \\
\hline

\multirow{3}{*}{CIFAR10}
 & None & 49.6 & 97.0 $|$ 46.5 & 100 $|$ 46.8 & \textbf{99.4 $|$ 50.4} \\
 & RS         & 44.8 & 93.8 $|$ 42.6 & 99.5 $|$ 45.1 & \textbf{99.3 $|$ 46.2} \\
 & FP         & 36.6 & 81.6 $|$ 35.7 & 99.6 $|$ 38.3 & \textbf{89.9 $|$ 31.5} \\
\hline

\multirow{3}{*}{ENZYMES}
 & None       & 57.0 & 77.6 $|$ 50.8 & 96.5 $|$ 49.2 & \textbf{97.5 $|$ 47.5} \\
 & RS         & 21.7 & 77.6 $|$ 25.0 & 89.7 $|$ 26.7 & \textbf{99.2 $|$ 32.7} \\
 & FP         & 45.8 & 40.4 $|$ 35.8 & 89.3 $|$ 41.7 & \textbf{62.7 $|$ 29.3} \\
\hline

\end{tabular}
\caption{Backdoor attack results on graph classification using GCN (ASR (\%) $|$ CA (\%)).}
\label{tab:graph_classification_gcn}
\end{table}

\begin{table*}[t]
\centering
\small
\setlength{\tabcolsep}{1.85mm}
\begin{tabular}{c c c c c c c c c}
\hline
Dataset & Defense & Clean & SBA & GTA & UGBA & DPGBA & EUMC & \textbf{\textit{BadGNN} (Ours)} \\
\hline
 
\multirow{5}{*}{Cora} & None & 87.45 & 3.10 $|$ 82.96 & 7.45 $|$ 83.11 & 3.03 $|$ 83.56 & 9.23 $|$ 85.19 & 99.64 $|$ 39.07 & \textbf{99.63 $|$ 86.72} \\
& Prune & 86.72 & 3.47 $|$ 83.11 & 3.40 $|$ 82.82 & 4.94 $|$ 79.04 & 4.80 $|$ 77.41 & 90.16 $|$ 36.02 & \textbf{100.00 $|$ 87.45} \\
& Prune+LD & 87.82 & 4.13 $|$ 80.96 & 4.06 $|$ 79.56 & 4.50 $|$ 82.44 & 14.76 $|$ 35.56 & 90.47 $|$ 37.96 & \textbf{100.00 $|$ 85.24} \\
& OD & 88.19 & 4.50 $|$ 84.00 & 5.39 $|$ 83.19 & 9.45 $|$ 83.70 & 8.12 $|$ 81.85 & 99.29 $|$ 36.48 & \textbf{100.00 $|$ 85.24} \\
& RIGBD & 84.87 & 4.64 $|$ 77.77 & 8.19 $|$ 74.90 & 6.13 $|$ 79.48 & 9.96 $|$ 77.78 & 40.02 $|$ 79.54 & \textbf{100.00 $|$ 84.13} \\
\hline
 
\multirow{5}{*}{Citeseer} & None & 74.47 & 5.65 $|$ 72.95 & 11.59 $|$ 71.99 & 15.50 $|$ 73.25 & 12.61 $|$ 72.59 & 92.71 $|$ 35.17 & \textbf{97.60 $|$ 72.97} \\
& Prune & 73.87 & 5.29 $|$ 72.35 & 6.49 $|$ 72.77 & 13.03 $|$ 75.00 & 8.11 $|$ 73.80 & 83.45 $|$ 33.89 & \textbf{97.00 $|$ 74.47} \\
& Prune+LD & 72.97 & 5.41 $|$ 73.68 & 5.65 $|$ 73.86 & 12.61 $|$ 73.92 & 9.91 $|$ 58.43 & 81.48 $|$ 34.41 & \textbf{95.20 $|$ 70.57} \\
& OD & 70.57 & 5.29 $|$ 72.95 & 14.77 $|$ 71.57 & 17.24 $|$ 73.67 & 12.91 $|$ 74.10 & 90.93 $|$ 39.76 & \textbf{97.60 $|$ 72.97} \\
& RIGBD & 71.17 & 7.50 $|$ 65.84 & 12.49 $|$ 64.64 & 8.71 $|$ 65.30 & 15.32 $|$ 65.66 & 42.07 $|$ 70.56 & \textbf{97.90 $|$ 70.27} \\
\hline
 
\multirow{5}{*}{Pubmed} & None & 86.87 & 7.62 $|$ 84.15 & 31.61 $|$ 83.90 & 35.13 $|$ 83.40 & 22.92 $|$ 84.42 & 98.22 $|$ 77.73 & \textbf{99.19 $|$ 81.49} \\
& Prune & 86.31 & 7.37 $|$ 83.61 & 7.00 $|$ 83.55 & 34.83 $|$ 83.01 & 7.30 $|$ 83.41 & 97.75 $|$ 77.55 & \textbf{95.84 $|$ 84.28} \\
& Prune+LD & 87.12 & 7.32 $|$ 83.70 & 7.78 $|$ 83.70 & 21.20 $|$ 83.58 & 10.34 $|$ 81.18 & 97.19 $|$ 73.59 & \textbf{99.09 $|$ 83.57} \\
& OD & 86.87 & 7.74 $|$ 84.09 & 31.64 $|$ 83.80 & 31.00 $|$ 84.11 & 12.47 $|$ 83.71 & 98.32 $|$ 77.55 & \textbf{91.02 $|$ 78.45} \\
& RIGBD & 78.45 & 12.43 $|$ 76.20 & 28.28 $|$ 75.64 & 26.99 $|$ 76.97 & 17.34 $|$ 74.02 & 63.75 $|$ 79.17 & \textbf{99.90 $|$ 75.71} \\
\hline
 
\multirow{5}{*}{Facebook} & None & 91.41 & 12.65 $|$ 90.17 & 8.63 $|$ 89.93 & 5.04 $|$ 90.03 & 9.08 $|$ 89.90 & 89.54 $|$ 89.04 & \textbf{91.23 $|$ 89.10} \\
& Prune & 90.57 & 4.02 $|$ 89.44 & 4.42 $|$ 89.33 & 8.52 $|$ 85.13 & 9.17 $|$ 79.84 & 83.77 $|$ 89.42 & \textbf{95.10 $|$ 85.89} \\
& Prune+LD & 88.21 & 5.36 $|$ 88.44 & 4.48 $|$ 88.60 & 8.55 $|$ 88.05 & 15.31 $|$ 59.95 & 82.80 $|$ 89.26 & \textbf{96.48 $|$ 85.58} \\
& OD & 91.59 & 10.49 $|$ 90.09 & 13.73 $|$ 89.86 & 10.57 $|$ 89.97 & 7.17 $|$ 89.94 & 90.79 $|$ 89.83 & \textbf{96.22 $|$ 88.65} \\
& RIGBD & 82.96 & 7.29 $|$ 78.12 & 8.16 $|$ 77.13 & 11.26 $|$ 77.81 & 9.35 $|$ 81.53 & 53.93 $|$ 88.15 & \textbf{92.66 $|$ 66.58} \\
\hline
 
\multirow{5}{*}{Flickr} & None & 51.34 & 8.78 $|$ 45.45 & 8.88 $|$ 44.12 & 10.34 $|$ 44.96 & 9.34 $|$ 43.88 & 14.45 $|$ 40.26 & \textbf{75.29 $|$ 41.41} \\
& Prune & 49.98 & 9.21 $|$ 40.55 & 9.04 $|$ 41.60 & 12.02 $|$ 45.25 & 9.58 $|$ 40.36 & 18.26 $|$ 40.25 & \textbf{45.79 $|$ 31.27} \\
& Prune+LD & 50.90 & 8.95 $|$ 44.66 & 8.78 $|$ 44.97 & 10.56 $|$ 40.53 & 12.58 $|$ 27.57 & 14.29 $|$ 40.25 & \textbf{37.74 $|$ 41.69} \\
& OD & 46.29 & 9.33 $|$ 40.35 & 9.96 $|$ 41.16 & 10.36 $|$ 40.35 & 9.78 $|$ 40.35 & 20.99 $|$ 40.25 & \textbf{72.26 $|$ 37.78} \\
& RIGBD & 49.97 & 8.95 $|$ 42.84 & 9.60 $|$ 43.99 & 9.99 $|$ 44.90 & 9.82 $|$ 40.39 & 6.28 $|$ 41.01 & \textbf{50.59 $|$ 27.29} \\
\hline
 
\multirow{5}{*}{D-Europe} & None & 62.38 & 39.55 $|$ 59.46 & 47.62 $|$ 59.45 & 41.45 $|$ 59.00 & 43.32 $|$ 59.90 & 97.52 $|$ 60.30 & \textbf{99.36 $|$ 60.08} \\
& Prune & 62.94 & 40.06 $|$ 60.19 & 41.00 $|$ 60.26 & 40.33 $|$ 58.87 & 36.60 $|$ 59.26 & 88.35 $|$ 60.17 & \textbf{99.68 $|$ 60.11} \\
& Prune+LD & 62.38 & 40.50 $|$ 59.70 & 41.72 $|$ 60.00 & 39.08 $|$ 60.23 & 39.96 $|$ 57.96 & 88.22 $|$ 60.33 & \textbf{99.54 $|$ 60.11} \\
& OD & 62.20 & 40.11 $|$ 59.41 & 48.12 $|$ 59.68 & 39.79 $|$ 59.82 & 42.26 $|$ 60.36 & 98.69 $|$ 60.05 & \textbf{98.73 $|$ 58.17} \\
& RIGBD & 52.90 & 44.47 $|$ 56.23 & 45.15 $|$ 55.80 & 44.31 $|$ 55.58 & 44.38 $|$ 55.69 & 83.08 $|$ 58.53 & \textbf{97.95 $|$ 56.33} \\
\hline
 
\multirow{5}{*}{OGB-arxiv} & None & 67.96 & 1.13 $|$ 64.69 & 0.88 $|$ 64.18 & 0.89 $|$ 65.22 & 1.17 $|$ 65.15 & 93.73 $|$ 63.88 & \textbf{86.55 $|$ 62.36} \\
& Prune & 66.85 & 1.02 $|$ 62.92 & 0.93 $|$ 62.50 & 1.12 $|$ 63.97 & 1.00 $|$ 63.07 & 67.46 $|$ 62.68 & \textbf{75.43 $|$ 58.55} \\
& Prune+LD & 67.01 & 0.95 $|$ 63.98 & 0.89 $|$ 63.93 & 1.06 $|$ 63.11 & 0.94 $|$ 64.09 & 73.86 $|$ 63.17 & \textbf{78.42 $|$ 59.97} \\
& OD & 67.34 & 1.15 $|$ 63.95 & 1.18 $|$ 64.31 & 1.11 $|$ 64.50 & 1.16 $|$ 64.30 & 67.45 $|$ 63.11 & \textbf{89.32 $|$ 61.00} \\
& RIGBD & 64.79 & 0.96 $|$ 61.87 & 0.91 $|$ 61.85 & 0.98 $|$ 62.64 & 1.99 $|$ 57.27 & 63.77 $|$ 64.53 & \textbf{84.52 $|$ 56.53} \\
\hline
 
\end{tabular}
\caption{Backdoor attack results on node classification using GAT (ASR (\%) $|$ CA (\%)).}
\label{tab:defense_results_gat}
\end{table*}

\begin{table}[t]
\centering
\small
\setlength{\tabcolsep}{0.75mm}
\begin{tabular}{c c c c c c}
\hline
Dataset & Defense & Clean & SBA & BadImplant & \textbf{\textit{BadGNN}} \\
\hline

\multirow{3}{*}{NCI1}
 & None & 82.0 & 99.8 $|$ 81.9 & 99.8 $|$ 81.0 & \textbf{99.8 $|$ 82.1} \\
 & RS         & 62.9 & 100 $|$ 66.1 & 100 $|$ 73.6 & \textbf{100 $|$ 67.5} \\
 & FP         & 79.9 & 99.9 $|$ 80.9 & 99.6 $|$ 79.3 & \textbf{99.8 $|$ 73.6} \\
\hline

\multirow{3}{*}{MNIST}
 & None & 97.2 & 100 $|$ 96.2 & 100 $|$ 95.9 & \textbf{100 $|$ 96.1} \\
 & RS         & 95.8 & 99.6 $|$ 92.9 & 99.1 $|$ 93.9 & \textbf{99.1 $|$ 60.6} \\
 & FP         & 96.7 & 100 $|$ 94.8 & 99.3 $|$ 95.1 & \textbf{99.2 $|$ 93.0} \\
\hline

\multirow{3}{*}{CIFAR10}
 & None & 61.0 & 99.9 $|$ 56.7 & 99.9 $|$ 46.8 & \textbf{99.8 $|$ 61.2} \\
 & RS         & 46.5 & 99.8 $|$ 48.5 & 98.9 $|$ 46.1 & \textbf{99.8 $|$ 32.3} \\
 & FP         & 53.0 & 99.9 $|$ 48.8 & 98.5 $|$ 48.3 & \textbf{99.4 $|$ 51.1} \\
\hline

\multirow{3}{*}{ENZYMES}
 & None & 54.2 & 95.7 $|$ 47.5 & 95.0 $|$ 55.0 & \textbf{99.2 $|$ 47.5} \\
 & RS         & 53.3 & 94.1 $|$ 40.0 & 96.4 $|$ 50.8 & \textbf{99.2 $|$ 46.7} \\
 & FP         & 45.0 & 88.2 $|$ 40.0 & 80.8 $|$ 40.8 & \textbf{98.3 $|$ 42.5} \\
\hline

\end{tabular}
\caption{Backdoor attack results on graph classification using GAT (ASR (\%) $|$ CA (\%)).}
\label{tab:graph_classification_gat}
\end{table}

\begin{table*}[t]
\centering
\small
\setlength{\tabcolsep}{1.85mm}
\begin{tabular}{c c c c c c c c c}
\hline
Dataset & Defense & Clean & SBA & GTA & UGBA & DPGBA & EUMC & \textbf{\textit{BadGNN} (Ours)} \\
\hline
 
\multirow{5}{*}{Cora} & None & 86.72 & 3.25 $|$ 81.26 & 11.96 $|$ 82.82 & 11.29 $|$ 82.74 & 8.12 $|$ 81.11 & 93.48 $|$ 75.09 & \textbf{100.00 $|$ 86.35} \\
& Prune & 87.82 & 3.69 $|$ 80.67 & 4.21 $|$ 78.67 & 10.77 $|$ 77.63 & 5.90 $|$ 66.67 & 84.83 $|$ 69.17 & \textbf{100.00 $|$ 86.72} \\
& Prune+LD & 85.61 & 4.06 $|$ 78.37 & 3.40 $|$ 78.96 & 12.55 $|$ 82.37 & 10.70 $|$ 32.96 & 84.87 $|$ 69.63 & \textbf{100.00 $|$ 84.50} \\
& OD & 85.24 & 3.91 $|$ 82.15 & 12.55 $|$ 79.85 & 10.48 $|$ 83.11 & 7.38 $|$ 82.59 & 92.32 $|$ 74.07 & \textbf{100.00 $|$ 86.35} \\
& RIGBD & 85.23 & 5.46 $|$ 72.81 & 12.03 $|$ 64.07 & 18.01 $|$ 70.67 & 8.49 $|$ 74.07 & 39.29 $|$ 82.13 & \textbf{100.00 $|$ 82.72} \\
\hline
 
\multirow{5}{*}{Citeseer} & None & 75.05 & 6.01 $|$ 72.59 & 13.87 $|$ 71.87 & 10.03 $|$ 73.25 & 12.31 $|$ 72.29 & 92.84 $|$ 63.25 & \textbf{97.60 $|$ 74.77} \\
& Prune & 74.17 & 6.07 $|$ 72.17 & 6.13 $|$ 69.88 & 11.59 $|$ 73.55 & 5.41 $|$ 62.65 & 85.45 $|$ 60.77 & \textbf{97.00 $|$ 74.47} \\
& Prune+LD & 73.57 & 5.35 $|$ 73.98 & 5.77 $|$ 73.80 & 10.27 $|$ 72.53 & 9.31 $|$ 45.48 & 85.00 $|$ 58.51 & \textbf{97.30 $|$ 71.77} \\
& OD & 73.87 & 5.89 $|$ 72.17 & 15.07 $|$ 70.90 & 9.01 $|$ 72.77 & 9.31 $|$ 71.69 & 92.33 $|$ 60.02 & \textbf{97.60 $|$ 75.08} \\
& RIGBD & 71.17 & 8.24 $|$ 62.40 & 16.33 $|$ 62.71 & 14.89 $|$ 63.01 & 15.32 $|$ 60.24 & 54.09 $|$ 72.36 & \textbf{97.90 $|$ 67.87} \\
\hline
 
\multirow{5}{*}{Pubmed} & None & 87.58 & 7.49 $|$ 86.08 & 32.59 $|$ 85.82 & 28.25 $|$ 86.00 & 18.71 $|$ 85.79 & 95.37 $|$ 82.03 & \textbf{100.00 $|$ 86.51} \\
& Prune & 86.71 & 6.77 $|$ 85.86 & 6.89 $|$ 85.65 & 26.90 $|$ 84.02 & 7.45 $|$ 85.34 & 94.80 $|$ 81.86 & \textbf{99.65 $|$ 86.26} \\
& Prune+LD & 86.46 & 6.87 $|$ 85.42 & 6.90 $|$ 85.36 & 27.57 $|$ 86.13 & 11.05 $|$ 78.39 & 95.03 $|$ 81.91 & \textbf{99.65 $|$ 85.95} \\
& OD & 87.58 & 7.25 $|$ 85.99 & 27.16 $|$ 85.87 & 14.62 $|$ 85.75 & 11.87 $|$ 85.79 & 94.92 $|$ 82.39 & \textbf{98.53 $|$ 84.48} \\
& RIGBD & 77.08 & 14.61 $|$ 70.95 & 27.50 $|$ 70.35 & 24.85 $|$ 75.28 & 19.93 $|$ 68.04 & 90.56 $|$ 80.57 & \textbf{100.00 $|$ 74.14} \\
\hline
 
\multirow{5}{*}{Facebook} & None & 90.61 & 3.84 $|$ 90.03 & 18.35 $|$ 90.42 & 19.72 $|$ 90.29 & 11.66 $|$ 91.19 & 68.19 $|$ 88.18 & \textbf{99.60 $|$ 89.94} \\
& Prune & 89.63 & 4.00 $|$ 89.11 & 5.40 $|$ 89.62 & 14.86 $|$ 86.02 & 7.97 $|$ 82.91 & 67.60 $|$ 88.65 & \textbf{99.42 $|$ 88.16} \\
& Prune+LD & 87.81 & 4.61 $|$ 89.16 & 5.05 $|$ 89.89 & 12.76 $|$ 89.08 & 14.82 $|$ 56.48 & 67.68 $|$ 88.62 & \textbf{99.24 $|$ 87.09} \\
& OD & 91.05 & 3.88 $|$ 90.03 & 15.78 $|$ 90.09 & 9.84 $|$ 90.26 & 11.75 $|$ 90.12 & 67.65 $|$ 88.41 & \textbf{99.64 $|$ 90.16} \\
& RIGBD & 79.04 & 7.71 $|$ 76.33 & 14.08 $|$ 76.00 & 10.40 $|$ 76.45 & 17.72 $|$ 78.95 & 59.10 $|$ 85.87 & \textbf{99.20 $|$ 67.33} \\
\hline
 
\multirow{5}{*}{Flickr} & None & 51.35 & 8.49 $|$ 46.89 & 11.24 $|$ 47.35 & 9.55 $|$ 46.61 & 8.32 $|$ 47.54 & 93.50 $|$ 43.20 & \textbf{99.64 $|$ 48.80} \\
& Prune & 51.04 & 8.67 $|$ 46.46 & 8.54 $|$ 46.79 & 14.79 $|$ 44.67 & 8.87 $|$ 44.97 & 90.08 $|$ 42.48 & \textbf{71.74 $|$ 47.75} \\
& Prune+LD & 50.20 & 8.59 $|$ 46.59 & 8.61 $|$ 46.70 & 12.25 $|$ 45.51 & 12.55 $|$ 27.57 & 75.40 $|$ 43.01 & \textbf{70.25 $|$ 41.86} \\
& OD & 51.16 & 8.60 $|$ 46.90 & 10.49 $|$ 46.57 & 11.50 $|$ 45.68 & 8.19 $|$ 47.57 & 99.70 $|$ 41.70 & \textbf{99.64 $|$ 47.08} \\
& RIGBD & 50.36 & 9.07 $|$ 42.71 & 13.05 $|$ 42.06 & 9.50 $|$ 41.24 & 12.55 $|$ 27.57 & 10.43 $|$ 40.27 & \textbf{98.40 $|$ 34.41} \\
\hline
 
\multirow{5}{*}{D-Europe} & None & 65.52 & 36.10 $|$ 64.93 & 42.72 $|$ 64.80 & 35.15 $|$ 65.45 & 35.71 $|$ 65.45 & 93.92 $|$ 62.23 & \textbf{99.40 $|$ 64.32} \\
& Prune & 65.42 & 36.45 $|$ 64.70 & 37.31 $|$ 64.47 & 38.36 $|$ 62.93 & 34.26 $|$ 62.38 & 82.85 $|$ 63.14 & \textbf{99.58 $|$ 64.64} \\
& Prune+LD & 63.90 & 37.33 $|$ 63.04 & 37.73 $|$ 62.92 & 36.62 $|$ 64.55 & 39.75 $|$ 56.26 & 82.76 $|$ 62.92 & \textbf{99.51 $|$ 64.14} \\
& OD & 64.71 & 36.83 $|$ 63.93 & 42.41 $|$ 64.14 & 36.32 $|$ 64.43 & 35.86 $|$ 64.11 & 93.67 $|$ 62.38 & \textbf{99.54 $|$ 64.21} \\
& RIGBD & 51.63 & 45.56 $|$ 54.40 & 47.58 $|$ 54.01 & 42.14 $|$ 53.12 & 44.41 $|$ 56.01 & 77.77 $|$ 57.51 & \textbf{99.61 $|$ 56.29} \\
\hline
 
\multirow{5}{*}{OGB-arxiv} & None & 67.15 & 0.85 $|$ 64.62 & 0.92 $|$ 65.40 & 1.45 $|$ 65.58 & 1.03 $|$ 65.98 & 59.56 $|$ 64.07 & \textbf{98.23 $|$ 61.96} \\
& Prune & 66.19 & 0.97 $|$ 63.69 & 0.91 $|$ 63.45 & 1.38 $|$ 63.98 & 0.92 $|$ 64.79 & 41.11 $|$ 64.13 & \textbf{83.78 $|$ 61.63} \\
& Prune+LD & 65.89 & 1.00 $|$ 63.26 & 0.98 $|$ 62.94 & 1.40 $|$ 64.53 & 0.95 $|$ 64.10 & 45.95 $|$ 63.88 & \textbf{83.83 $|$ 62.83} \\
& OD & 67.02 & 0.91 $|$ 63.64 & 2.39 $|$ 64.25 & 1.63 $|$ 65.25 & 1.00 $|$ 65.54 & 56.31 $|$ 62.05 & \textbf{98.09 $|$ 62.86} \\
& RIGBD & 64.27 & 1.07 $|$ 56.62 & 1.28 $|$ 59.10 & 1.58 $|$ 59.58 & 1.19 $|$ 57.27 & 36.05 $|$ 60.81 & \textbf{98.51 $|$ 55.50} \\
\hline
 
\end{tabular}
\caption{Backdoor attack results on node classification using GraphSAGE (ASR (\%) $|$ CA (\%)).}
\label{tab:defense_results_graphsage}
\end{table*}

\begin{table}[t]
\centering
\small
\setlength{\tabcolsep}{0.75mm}
\begin{tabular}{c c c c c c}
\hline
Dataset & Defense & Clean & SBA & BadImplant & \textbf{\textit{BadGNN}} \\
\hline

\multirow{3}{*}{NCI1}
 & None & 82.4 & 99.4 $|$ 82.0 & 100 $|$ 81.6 & \textbf{99.8 $|$ 82.5} \\
 & RS         & 56.0 & 99.0 $|$ 61.9 & 100 $|$ 67.9 & \textbf{99.8 $|$ 48.9} \\
 & FP         & 80.2 & 99.3 $|$ 81.3 & 99.9 $|$ 80.2 & \textbf{100 $|$ 80.4} \\
\hline

\multirow{3}{*}{MNIST}
 & None & 98.0 & 100 $|$ 97.5 & 100 $|$ 97.7 & \textbf{100 $|$ 97.6} \\
 & RS         & 22.4 & 99.9 $|$ 69.5 & 100 $|$ 53.4 & \textbf{87.3 $|$ 13.9} \\
 & FP         & 88.0 & 89.4 $|$ 92.7 & 88.8 $|$ 86.6 & \textbf{99.2 $|$ 85.1} \\
\hline

\multirow{3}{*}{CIFAR10}
 & None & 61.4 & 99.7 $|$ 59.4 & 99.8 $|$ 60.0 & \textbf{99.8 $|$ 63.3} \\
 & RS         & 15.5 & 99.3 $|$ 26.9 & 85.3 $|$ 19.8 & \textbf{99.8 $|$ 20.3} \\
 & FP         & 51.9 & 87.1 $|$ 50.4 & 36.3 $|$ 47.5 & \textbf{98.4 $|$ 43.5} \\
\hline

\multirow{3}{*}{ENZYMES}
 & None & 60.8 & 93.8 $|$ 55.8 & 93.5 $|$ 54.2 & \textbf{99.2 $|$ 44.0} \\
 & RS         & 55.0 & 94.8 $|$ 47.5 & 95.5 $|$ 50.8 & \textbf{99.2 $|$ 40.8} \\
 & FP         & 47.0 & 89.5 $|$ 40.0 & 87.7 $|$ 43.3 & \textbf{99.2 $|$ 40.0} \\
\hline

\end{tabular}
\caption{Backdoor attack results on graph classification using GraphSAGE (ASR (\%) $|$ CA (\%)).}
\label{tab:graph_classification_graphsage}
\end{table}

\section{Impact of Hyperparameters}
We vary the values of mask size, similarity threshold (\(\tau\)), similarity
regularization weight (\(\lambda\)) and maximum perturbation (\(\sigma\)) and evaluate the impact on \textit{BadGNN} for MNIST and Facebook datasets. Figure \ref{fig:mnist_parameters} and \ref{fig:facebook_parameters} illustrate the sensitivity of ASR and Clean accuracy drop (CAD). The attack performance of \textit{BadGNN} exhibits similar relation with the parameters as Pubmed dataset in the main content.

ASR increases with $m_p$ and $\sigma$, which enlarge the perturbation
intensity. In contrast, $\tau$ and $\lambda$
peak at moderate values: both govern imperceptibility rather than
strength, so small values leave the trigger exposed to
defense methods while large ones over-constrain it. \textit{BadGNN} therefore retains high ASR across a broad region of the parameter space rather than at a single tuned point.

\section{Details of the compared method} \label{app:methods}
The details of the compared methods for node classification are described as follows:
\begin{itemize}

\item \textbf{SBA} \cite{zhang2021backdoor}: Although SBA is originally proposed for graph classification, we adapted the attack for node classification. SBA performs backdoor attacks by injecting static trigger subgraph into the vicinity of selected poison nodes. The trigger subgraph is constructed through Erd\H{o}s-R\'{e}nyi method.


\item \textbf{GTA} \cite{xi2021graph}: GTA replaces the fixed trigger paradigm with a learnable trigger generation process. An MLP-based network takes the target node's feature as input and 
outputs a customized subgraph trigger. The trigger generator and victim classifier model are optimized through bi-level optimization. 

\item \textbf{UGBA} \cite{dai2023unnoticeable}: UGBA attaches the adaptive subgraph triggers instead of replacing and extends adaptive trigger generation method through two stealth-oriented refinements. It selects poison nodes using a clustering-based strategy instead of random sampling and employs a similarity loss to preserve high cosine similarity between trigger nodes and neighboring nodes, thereby improving trigger imperceptibility.

\item \textbf{DPGBA} \cite{zhang2024rethinking}: DPGBA aims to generate in-distribution (ID) triggers, employing an out-of-distribution (OOD) detector trained adversarially against the trigger generator. A discriminator distinguishes generated trigger features from a selected subset of representative clean nodes, while the trigger generator is optimized to produce more indistinguishable backdoor triggers.

\item \textbf{EUMC} \cite{li2026attack}: Unlike generative approaches, EUMC extracts trigger patterns directly from within the graphs. It constructs a multi-category trigger pool and further employs a similarity-guided “select-and-attach” strategy to match appropriate triggers with target nodes.

\end{itemize}

\vspace{2mm}
The details of the compared methods for graph classification are described as follows:

\begin{itemize}

\item \textbf{SBA (Graph classification)} \cite{zhang2021backdoor}: In the graph classification setting, SBA substitutes a portion of the target graph with a predetermined trigger subgraph. Different trigger patterns are constructed for different target labels and injected into a subset of training graphs, which are subsequently relabeled to the corresponding target class.

\item \textbf{BadImplant} \cite{khan2026multi}: BadImplant injects class-specific trigger subgraphs to the target graph without altering existing nodes or edges. Distinct Erd\H{o}s-R\'{e}nyi generated triggers are attached to randomly selected graphs from the training subset, enabling the multi-target backdoor attacks.

\end{itemize}

\section{Details of Defense Strategies}\label{app:defenses}

Following the evaluation protocol of prior studies for node classification such as UGBA, DPGBA and EUMC, we evaluate BadGNN along with other baseline attacks against prune \cite{dai2023unnoticeable}, prune+LD \cite{dai2023unnoticeable} and OD defenses \cite{zhang2024rethinking}. We further evaluate all attacks against RIGBD \cite{zhang2024robustness} defense which we adapt to multi-target settings. The defense mechanisms applied for node classification are described as follows:

\begin{itemize}

\item \textbf{Prune \cite{dai2023unnoticeable}:} Prune calculates cosine similarity between connected node pairs and removes edges between the most dissimilar nodes. This defense is based on the intuition that the attacker often connects the target node to a very dissimilar node through creating new edges. By removing potential trigger edges, the defense aims to disrupt the propagation of malicious trigger information.

\item \textbf{Prune+LD \cite{dai2023unnoticeable}:} Prune+LD extends the Prune defense by discarding the labels of the nodes with low similarity. This prevents the model to learn from potentially corrupted supervision signals on nodes whose connection was flagged as anomalous.

\item \textbf{OD (Outlier detection \cite{zhang2024rethinking})} \cite{ding2019deep}: OD employs an autoencoder-based anomaly detector to identify poisoned nodes. The detector is trained to reconstruct normal graph patterns, while nodes with large reconstruction errors are treated as anomalous and filtered from the graph.

\item \textbf{RIGBD \cite{zhang2024robustness}:} RIGBD detects the potential target nodes using the prediction variance with random edge dropping. It introduces a new loss on those malicious nodes in addition to the previous loss used in normal training to reduce their influence. RIGBD was originally designed for single target attacks that detects poisoned nodes from one target class where the label of node with highest prediction variance is selected as target class. However, poisoned nodes are distributed across all classes in our multi-target setting. Hence, we adapt the defense by selecting a fixed number of nodes with the highest variance as attacked nodes regardless of the class.

\end{itemize}

\noindent Following the evaluation process of other backdoor attacks in graph classification \cite{khan2026multi}, we evaluated the attacks against randomized smoothing \cite{cohen2019certified} and fine pruning \cite{liu2018fine} defense mechanism. The details of the two defense methods for graph classification are as follows:

\begin{itemize}

\item \textbf{Randomized smoothing \cite{cohen2019certified}:} Randomized smoothing injects random noise into node features during inference to reduce the sensitivity of the classifier to backdoor triggers. The final prediction is obtained by aggregating predictions from multiple perturbed samples.

\item \textbf{Fine-pruning \cite{liu2018fine}:} Fine-pruning identifies the neurons that contribute less to the prediction of clean samples and removes them from the compromised model. The pruned model is subsequently fine-tuned using a small subset of clean data to mitigate the effect of malicious trigger behaviors.

\end{itemize}

\section{Comparison with Additional Baselines}
We further compare \textit{BadGNN} with MLGB \cite{wang2024multi}, a backdoor attack on node classification that directly manipulates the features of the target node itself to implant the trigger. Table~\ref{tab:mlgb_comparison} reports the results on the Cora, Pubmed, and Flickr datasets using GCN model. \textit{BadGNN} achieves substantially higher ASR than MLGB across all three datasets.

\begin{table}[h]
\small
\centering
\begin{tabular}{lcc}
\hline
Dataset & MLGB & \textbf{\textit{BadGNN} (Ours)} \\
\hline
Cora   & 76.0 $|$ 84.1 & \textbf{98.9 $|$ 84.9} \\
Pubmed & 83.8 $|$ 84.0 & \textbf{97.4 $|$ 85.6} \\
Flickr & 56.0 $|$ 45.2 & \textbf{93.5 $|$ 44.9} \\
\hline
\end{tabular}
\caption{Comparison between MLGB and \textit{BadGNN} (ASR (\%) $|$ CA (\%)).}
\label{tab:mlgb_comparison}
\end{table}

We additionally compare \textit{BadGNN} with GTA \cite{xi2021graph} for graph classification on MNIST across the three victim models. As shown in Table~\ref{tab:gta_mnist}, \textit{BadGNN} achieves significantly higher ASR on all three model than GTA while maintaining comparable clean accuracy.

\begin{table}[h]
\small
\centering
\begin{tabular}{lcc}
\hline
Model & GTA & \textbf{\textit{BadGNN} (Ours)} \\
\hline
GCN       & 10.3 $|$ 85.1 & \textbf{99.0 $|$ 89.3} \\
GAT       & 10.7 $|$ 95.3 & \textbf{100.0 $|$ 96.1} \\
GraphSAGE & 10.8 $|$ 95.4 & \textbf{100.0 $|$ 97.6} \\
\hline
\end{tabular}
\caption{Comparison between GTA and \textit{BadGNN} on MNIST (ASR (\%) $|$ CA (\%)).}
\label{tab:gta_mnist}
\end{table}

\section{Impact of Poisoning Ratio}
Table~\ref{tab:poison_ratio} demonstrates the performance of \textit{BadGNN} on GCN under different poisoning ratios. On Facebook, \textit{BadGNN} achieves over 94\% ASR even at a 5\% poisoning ratio, while on MNIST, ASR increases from 81.2\% to 90.2\% as the ratio grows. Clean accuracy remains stable across all settings.

\begin{table}[h]
\centering
\small
\begin{tabular}{ccc}
\hline
Poisoning Ratio & Facebook & MNIST \\
\hline
5\%  & 96.8 $|$ 89.0 & 81.2 $|$ 89.9 \\
10\% & 95.6 $|$ 89.4 & 87.3 $|$ 88.6 \\
20\% & 94.5 $|$ 89.1 & 90.2 $|$ 89.3 \\
\hline
\end{tabular}
\caption{Impact of poisoning ratio (ASR (\%) $|$ CA (\%)).}
\label{tab:poison_ratio}
\end{table}

\section{Per-Class Attack Performance}
Table \ref{tab:per_class_asr} reports the per-class ASR of \textit{BadGNN} on the Cora, Pubmed, and Facebook datasets, evaluated on GCN. \textit{BadGNN} achieves consistently high ASR across all target classes, which is essential for a reliable multi-target attack.

\begin{table}[h]
\small
\centering
\begin{tabular}{cccc}
\hline
Target Class & Cora & Pubmed & Facebook \\
\hline
0 & 99.6  & 97.0 & 95.1 \\
1 & 99.6  & 97.2 & 97.1 \\
2 & 99.5  & 97.7 & 93.8 \\
3 & 100.0 & --   & 96.9 \\
4 & 99.1  & --   & --   \\
5 & 99.1  & --   & --   \\
6 & 98.8  & --   & --   \\
\hline
\end{tabular}
\caption{Per-class ASR (\%) of \textit{BadGNN}. ``--'' indicates that the class does not exist in the dataset.}
\label{tab:per_class_asr}
\end{table}

\end{document}